\documentclass[letterpaper]{article}
\usepackage[preprint]{aaai2027}
\usepackage{fancyhdr}
\usepackage[hyphens]{url}
\usepackage{amsmath,amssymb,mathtools,bm}
\usepackage{graphicx}
\usepackage{natbib}
\usepackage{caption}
\usepackage{booktabs}
\usepackage{xcolor}
\usepackage{colortbl}
\usepackage{multirow}
\usepackage{algorithm}
\usepackage{algorithmic}
\usepackage{pgfplots}
\pgfplotsset{compat=1.18}

\definecolor{TableGroupGray}{gray}{0.965}
\definecolor{TableHeaderGray}{gray}{0.945}
\definecolor{TableOursGray}{gray}{0.920}
\definecolor{TableSquareGray}{gray}{0.56}
\definecolor{TakeawayBoxGray}{gray}{0.955}
\definecolor{BudgetGray}{HTML}{777777}
\definecolor{BudgetTeal}{HTML}{3F8582}
\definecolor{BudgetOrange}{HTML}{D66B35}
\newcommand{\tablegrouplabel}[1]{%
  \rule{0pt}{2.35ex}%
  \raisebox{0.15ex}{\textcolor{TableSquareGray}{\rule{0.68ex}{0.68ex}}}%
  \hspace{0.55em}\textit{#1}%
}
\newcommand{\takeawaybox}[1]{%
  \par\smallskip
  \noindent\begingroup
  \setlength{\fboxsep}{5pt}%
  \colorbox{TakeawayBoxGray}{%
    \parbox{\dimexpr\columnwidth-2\fboxsep\relax}{%
      \small\raggedright\textbf{Takeaway.} #1%
    }%
  }%
  \endgroup
  \par\smallskip
}

\title{Questions as Codes: Correcting Multimodal Reasoning at Test Time}
\author{
    Jianfeng Chen\textsuperscript{\rm 1}\equalcontrib,
    Meimei Zhang\textsuperscript{\rm 2}\equalcontrib,
    Shangqing Shi\textsuperscript{\rm 3,4},\\
    Haoliang Zhang\textsuperscript{\rm 5},
    Xiaoxuan Sun\textsuperscript{\rm 6},
    Xander Zhang\textsuperscript{\rm 7}\corresponding
}
\affiliations{
    \textsuperscript{\rm 1}\,Columbia University\quad \textsuperscript{\rm 2}\,Amazon\\
    \textsuperscript{\rm 3}\,University of California San Diego\quad \textsuperscript{\rm 4}\,Southeast University\\
    \textsuperscript{\rm 5}\,University of Oklahoma\quad \textsuperscript{\rm 6}\,University of Southern California\\
    \textsuperscript{\rm 7}\,National University of Singapore\\
    \texttt{jc6175@columbia.edu}    
}

\begin{document}
\maketitle
\pagestyle{fancy}
\thispagestyle{fancy}

\begin{abstract}
Reliable multimodal reasoning is increasingly important for understanding
images, charts, and videos, yet inference-time scaling often repeats the same
question and preserves shared perceptual errors. We seek to turn a fixed
test-time budget into complementary visual evidence that can revise, rather
than merely resample, a target answer. We introduce \emph{Question-Code
Verification} (QCV), which compiles relation-linked auxiliary questions as
redundant measurements of a shared scene state. QCV selects complementary
measurements in a covariance-whitened geometry and jointly projects calibrated
distributions from a frozen vision-language model onto semantically feasible
answer codes, requiring neither a learned verifier nor instance-level
annotations at test time. {With Qwen2.5-VL-7B, QCV achieves
88.9\% macro-average accuracy across CLEVR, GQA, and ChartQA.
It corrects 5.9\% of initial errors while preserving 99.5\%
of initially correct answers. By cross-checking answers to related
questions, QCV enables frozen models to correct perceptual errors
that persist under repeated sampling.}
\end{abstract}

\begin{links}
    \link{Project Page}{https://questions-as-codes.github.io/}
\end{links}

\section{Introduction}
\label{sec:introduction}

Vision-language models (VLMs) are increasingly expected to answer questions
that connect visual perception with compositional reasoning in real scenes
~\citep{hudson2019gqa}, charts~\citep{masry2022chartqa}, and videos
~\citep{gandhi2022agqadecomp}. Reliable answers in these settings matter
beyond benchmark accuracy: the same capabilities support document analysis,
quantitative decision making, and temporal event understanding. Yet a fluent
answer can conceal {a perceptual error, such as overlooking an
object obscured by snow~\citep{zhang2026multivariate}}, and additional reasoning does
not necessarily repair what the model failed to perceive.

Test-time scaling offers a natural response to this reliability problem.
Self-Consistency improves reasoning by sampling multiple paths for one
question and aggregating their answers~\citep{wang2023selfconsistency};
multimodal variants extend this idea with Best-of-$N$, beam search, and
MCTS~\citep{lin2025multimodalthoughtscaling}, while learned verifiers can rank
long multimodal solutions~\citep{sun2025mmverify}. These methods productively
exploit diversity when independent paths recover the correct solution, but
they continue to observe the same image through the same target question.
Consequently, a shared perceptual mistake can survive across samples and
through verifier selection. This limitation is not merely hypothetical:
test-time gains are substantially weaker on perception-centered tasks
~\citep{ahmadpour2025limits}, and increasing the number of chains can yield
little benefit once small VLMs converge on the same answer
~\citep{baxevanakis2026testtimescaling}. The central tension is therefore that
more inference-time computation need not provide more independent evidence.

\begin{figure}[t]
    \centering
    \includegraphics[width=\columnwidth]{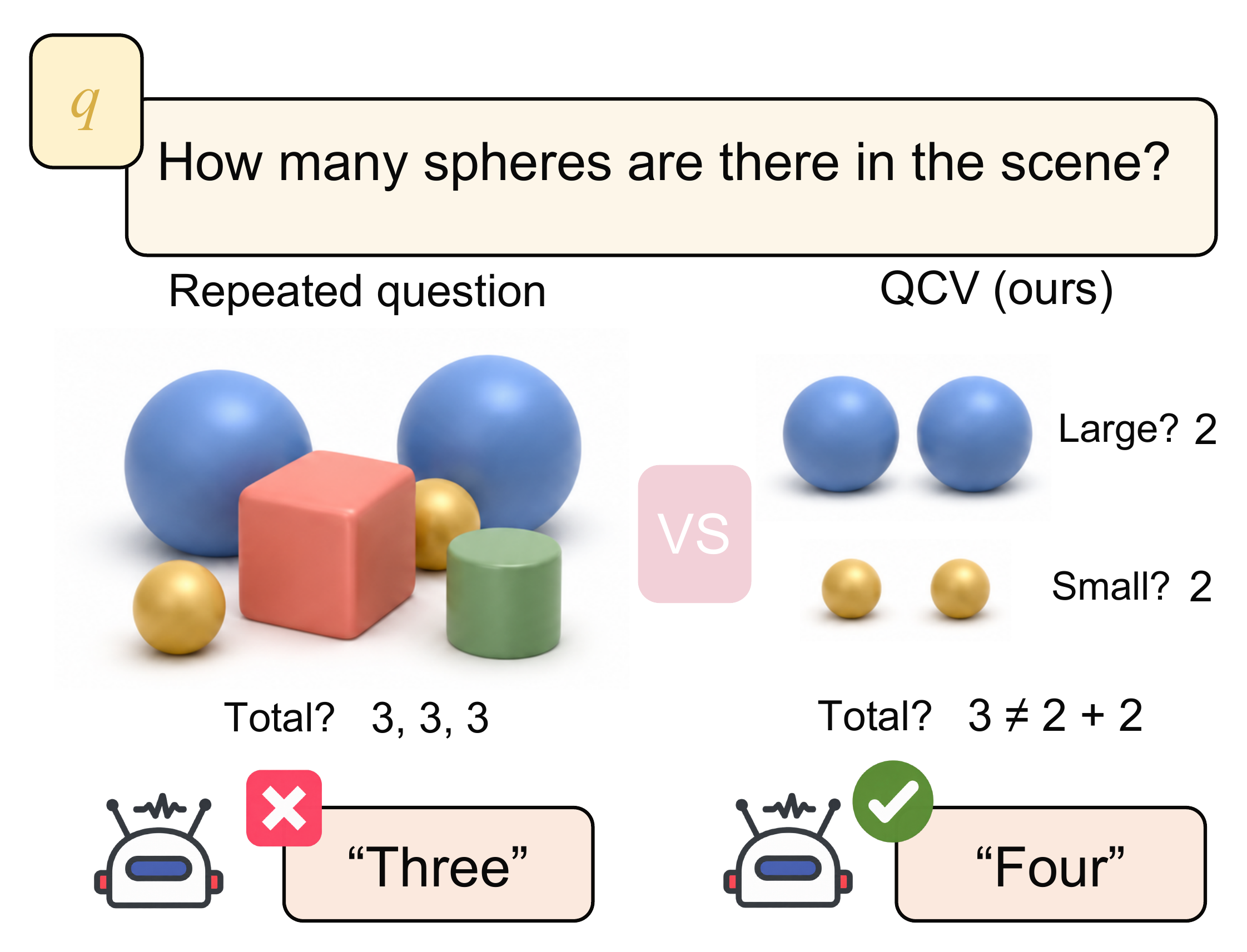}
    \caption{{\textbf{Repeating a question can preserve
    a counting error.} In this illustration ($B=3$), both methods use
    the full scene on the left for every call. Repeating the question
    yields ``three'' each time. QCV asks for the total and the counts
    of large and small spheres, shown separately on the right for clarity.
    Joint decoding corrects the predicted counts from $(3,2,2)$ to $(4,2,2)$.}}
    \label{fig:evidence_quality_teaser}
\end{figure}

Question decomposition attacks complexity from another direction.
Least-to-Most solves simpler subproblems sequentially
~\citep{zhou2023leasttomost}, and visual question decomposition learns to
generate relevant and grounded subquestions
~\citep{zhang2024visualquestiondecomposition}. Question DAGs further expose
where compositional video reasoning becomes inconsistent
~\citep{gandhi2022agqadecomp}. These advances make reasoning easier to execute
or audit, but their subquestions primarily represent intermediate steps
needed by a solution. They do not address how a limited set of questions
should be chosen as redundant checks when the objective is to correct, rather
than merely reconstruct, the original answer.

A parallel line of work shows that related visual answers should agree.
Perception subquestions reveal when a model reaches a reasoning answer from an
unsupported visual premise~\citep{selvaraju2020squint}; compositional
consistency objectives couple parent and child questions during training
~\citep{jing2022maintaining}, and logical implications can regularize related
question--answer propositions~\citep{tasconmorales2023logicalimplications}.
At test time, consistency over rephrasings can also identify unreliable
black-box predictions~\citep{khan2024consistencyuncertainty}. However, these
methods mainly train for consistency, diagnose contradictions, or abstain.
What remains missing is a test-time account of which related observations are
worth acquiring under a fixed budget and how their possibly correlated
evidence should revise the target answer of a frozen VLM.

{In monocular 3D perception, local detail and scene context
provide complementary cues from a single image~\citep{jiao2026large}.}
This work asks whether a fixed inference budget can be converted from repeated
solutions into complementary evidence that corrects multimodal answers. We
introduce \emph{Question-Code Verification} (QCV), which treats answers to
relation-linked questions as redundant observations of the same visual state.
At a high level, QCV chooses questions expected to provide complementary
evidence and reconciles their answer distributions according to explicit
semantic compatibility, without updating the VLM or using instance-level
annotations at test time.
{Figure~\ref{fig:evidence_quality_teaser} illustrates
how counting large and small spheres separately can expose an error
in the total.}

Our contributions are:
\begin{itemize}
    \item We identify correlated visual failure, rather than
    the raw number of sampled chains, as a central bottleneck in multimodal
    test-time scaling, and show that relation-linked questions preserve useful
    evidence when repeated target answers fail.
    \item We formulate test-time verification as
    acquiring and reconciling complementary questions, enabling a frozen VLM
    to correct structured image, chart, and video answers under a fixed call
    budget without a learned verifier.
    \item {We evaluate QCV on three benchmarks across
    three VLM families. Relative to target-only decoding, macro accuracy
    changes by $+0.08$ percentage points on Qwen2.5-VL-7B,
    $+4.2$ on LLaVA-OneVision-7B, and $+3.2$ on InternVL3-8B.}
\end{itemize}

\section{Related Work}
\label{sec:related_work}

\paragraph{Test-time scaling and verification.}
Self-Consistency pools answers~\citep{wang2023selfconsistency}.
VLMs use sampling, Best-of-$N$, beam search, or MCTS~\citep{lin2025multimodalthoughtscaling}. MM-Verify ranks chains~\citep{sun2025mmverify}.
Verification can outperform refinement, yet sampling may barely help perception~\citep{ahmadpour2025limits,baxevanakis2026testtimescaling}.
Scoring can obscure performance gaps~\citep{zhang2026solverprogressoutrunsselection,yang2026measurementfirst}.
Perturbations can shift pairwise rankings~\citep{yao2026perturbationsensitivitymaximumlikelihoodpairwise}.
Shared errors can survive verification~\citep{liu2026passingtests}. Accuracy can mask
grounding shifts~\citep{chen2026hiddenforgetting}. MCD ablates evidence~\citep{li2026mcd}.
TF-VPR refines place descriptors~\citep{wang2026tf}.
QCV varies only the questions.
Cue fusion spans multispectral detection~\citep{zhang2026adaptive}, navigation~\citep{fan2023swarm}, and knowledge tracing~\citep{zhou2026dfikt}.
WeGA fuses local and global MRI features~\citep{gao2025wegaweaklysupervisedgloballocalaffinity}. Focal U-Net does so in ultrasound~\citep{zhao2022focal}.
USV-DETR detects brief ultrasonic calls from fine-scale spectrogram features~\citep{wei2026usvdetr}.
SafeClick balances image and prompt features~\citep{gao2025safeclick}.
Trident weights threat predictions by confidence~\citep{wang2026trident}.
Error detection in NER and RAG varies by domain~\citep{zheng2026reliablefinancialnamedentity,liu2026ragscopeleakagecontrolledcostawareevidencegating}.
QCV discounts correlated errors via calibrated residual covariance.

\paragraph{Subquestions for visual reasoning.}
Least-to-Most {solves subproblems sequentially}~\citep{zhou2023leasttomost}.
{SkillReason retrieves skills implicit in a request~\citep{jiang2026skillreason}.}
Perception subquestions probe VQA grounding~\citep{selvaraju2020squint},
question DAGs expose inconsistent video reasoning~\citep{gandhi2022agqadecomp},
and models learn when to split questions~\citep{zhang2024visualquestiondecomposition}.
Tutor rubrics value hints that leave the answer open~\citep{yao2026beyond}.
VQA questions can share errors.
Prompts add context or rules~\citep{lin2026retrievaldiversity,xiao2026cora,xiao2026yang},
while RDCO penalizes redundancy~\citep{zhang2026rdco}.
QCV asks questions independently and ranks sets by
target-class separation after covariance whitening.

\paragraph{Consistency across related VQA answers.}
Training can couple compositional questions to subquestions~\citep{jing2022maintaining}
or enforce pairwise implications~\citep{tasconmorales2023logicalimplications}.
Black-box tests can reveal errors~\citep{khan2024consistencyuncertainty,10.1145/3831662.3844170}.
Compo-ReAlign links primitives to compositions~\citep{xiao2026comporealign}
and TPC extracts shared meaning across captions~\citep{yu2026partialconstraint}. Disagreement alone cannot guide correction.
ARSM-Agent checks clinical evidence~\citep{hu2026research}.
SSADS scores both item condition and evidence quality in return notes~\citep{he2026semantic}. MuSK checks suspect nodes in provenance subgraphs~\citep{ma2026musk}.
GuidedNet refines organ pseudo-labels using labeled scans~\citep{zhao2024guidednet}.
Medical active learning can use a consistency loss~\citep{wang2026synergistic}.
QCV projects calibrated answer distributions onto a feasible code.


\section{Method}
\label{sec:method}

\begin{figure*}[t]
    \centering
    \includegraphics[width=\textwidth]
    {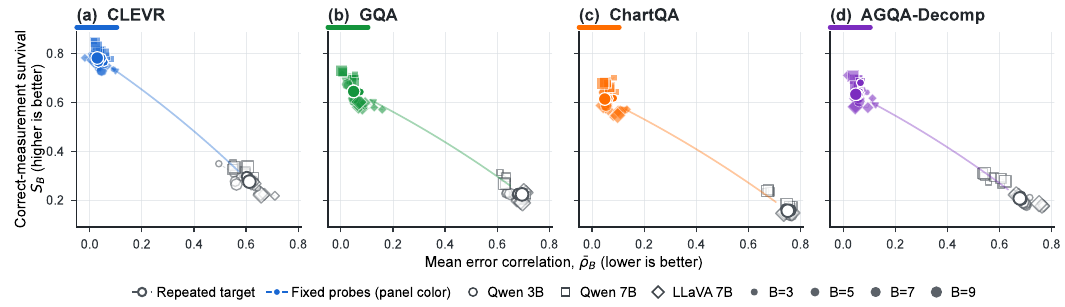}
    \caption{
    \textbf{Failure geometry by dataset across test-time budgets.}
    Each panel contains six model--relation settings. Thin paths show
    individual settings and haloed paths show their medians; marker shape
    identifies the VLM and area encodes the budget. Repeats are gray and
    hollow, whereas probes are colored and filled. {At $B=9$, each arrow
    points from the median for repeated targets to the median for fixed probes.}
    }
    \label{fig:preliminary_failure_geometry}
\end{figure*}

\subsection{Preliminary Study}
\label{sec:preliminary}

\paragraph{Setup and metrics.}
We study 24 settings formed by three frozen VLMs, four benchmarks, and
two relation families, with 320 targets per setting. For
$B\in\{3,5,7,9\}$, we compare $B$ evaluations of the target question
with one target evaluation and $B-1$ fixed, unoptimized probes. These
probes measure related facts but do not revise the target prediction.
{Within each setting, $\bar\rho_B$ averages pairwise Pearson
correlations between binary error indicators. The effective count is
$B_{\mathrm{eff}}=\min\{B,B/[1+(B-1)\bar\rho_B]\}$.
When the first answer is wrong, $S_B$ measures the mean fraction of
the remaining $B-1$ answers that are correct.}

\paragraph{Results and implication.}
As $B$ increases from 3 to 9, repeated evaluations remain highly redundant:
their median $(\bar{\rho}_B,S_B)$ stays near $(0.68,0.22)$, while
$B_{\mathrm{eff}}$ increases only from $1.28$ to $1.39$. At $B=9$,
fixed probes instead reach $(0.046,0.671)$ and
$B_{\mathrm{eff}}=6.56$, improving both metrics in all 24 paired
settings. This contrast motivates QCV's relation-linked questions,
reliability-aware selection, and constrained decoding.

\subsection{Overview}
\label{sec:method_overview}
Given an input $u=(I,q_0)$ and a budget of $B$ question evaluations,
\emph{Question-Code Verification} (QCV) uses complementary measurements
of the same image to verify and, when supported, correct the target
answer. Figure~\ref{fig:qcv_pipeline} summarizes its deterministic
pipeline. A typed compiler maps $q_0$ to an ordered auxiliary pool
$\mathcal P(u)$ and executable answer constraints. A
covariance-whitened criterion then selects exactly $B-1$ auxiliaries.
The frozen VLM scores the full answer alphabet of the target and each
selected auxiliary, and a joint decoder projects their distributions
onto the feasible code. The same residual covariance guides both
question selection and decoding.

\subsection{Typed Questions and Feasible Codes}
\label{sec:typed_code}
The compiler sees only $q_0$ and a fixed task grammar; neither the image
nor instance-specific annotations enter it. The frozen VLM is the only
component that receives the image. For each generated question $q_k$,
the compiler assigns a canonical role $\tau_k$, a finite answer alphabet
$\mathcal Y_{\tau_k}$, and a template index for deterministic ordering.
It also emits Boolean predicates $g_r$ that test whether an answer tuple
is jointly valid. {The compiler requires a unique template match with valid slot
types and removes duplicate questions. For example, the counts of two
complementary sets must add up to the total.}

Let $Q$ be an auxiliary set and $\bar Q=\{q_0\}\cup Q$. For an answer
tuple $\bm a=(a_k)_{q_k\in\bar Q}$, represent each $a_k$ by the one-hot
block $\bm e_{\tau_k}(a_k)$ in the canonical order of
$\mathcal Y_{\tau_k}$. Their concatenation is
$\bm c_{\bar Q}(\bm a)=
\operatorname{col}_{q_k\in\bar Q}\bm e_{\tau_k}(a_k)$.
The feasible codebook and its target-answer classes are
\begin{equation}
\begin{aligned}
\mathcal C_{\bar Q}
&=
\left\{
\bm c_{\bar Q}(\bm a):
\bm a\in\prod_{q_k\in\bar Q}\mathcal Y_{\tau_k},
\ g_r(\bm a)=1\ \forall r
\right\},\\
\mathcal C_{\bar Q}(y)
&=
\left\{
\bm c\in\mathcal C_{\bar Q}:a_0=y
\right\}.
\end{aligned}
\label{eq:main_codebook}
\end{equation}
The decoder identifies the correct class $\mathcal C_{\bar Q}(y)$
rather than reconstructing the scene. Numerical answers use finite
task-level alphabets and the same one-hot representation as categorical
answers; the predicates $g_r$, not scalar distance, encode their
arithmetic structure.

\begin{figure*}[t]
\centering
\includegraphics[width=0.96\textwidth,pagebox=cropbox]{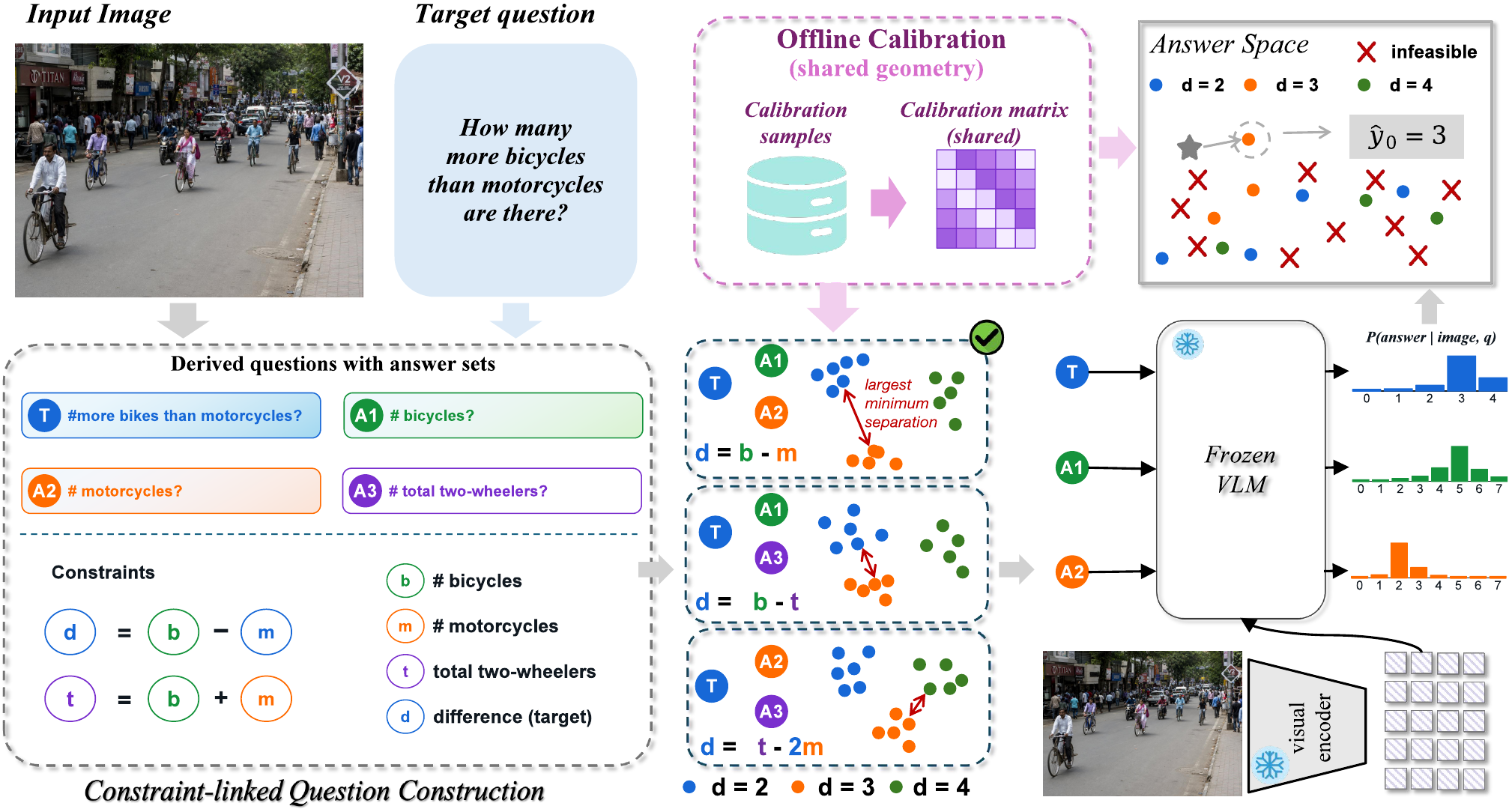}
\caption{\textbf{QCV pipeline on a counting-difference example.}
The compiler derives constraint-linked auxiliary questions from the
target. QCV selects a fixed-budget subset in a calibrated residual
geometry, scores complete answer distributions with the frozen VLM,
and projects them onto the feasible code to return $\hat y_0=3$.}
\label{fig:qcv_pipeline}
\end{figure*}

\subsection{Role-Aligned Probabilistic Measurements}
\label{sec:probabilistic_measurements}
Each role $\tau$ fixes an answer alphabet and coordinate order, so
calibration remains aligned across different surface forms and entity
names. If the canonical form of answer $a$ tokenizes as
$a_{1:L(a)}$, its length-normalized teacher-forced score, calibrated
distribution, and stacked observation are
\begin{equation}
\begin{aligned}
\ell_k(a)
&=
\frac{1}{L(a)}
\sum_{t=1}^{L(a)}
\log p_\theta(a_t\mid I,q_k,a_{<t}),\\
\bm p_k[a]
&=
\frac{\exp(\ell_k(a)/T_{\tau_k})}
{\sum_{b\in\mathcal Y_{\tau_k}}\exp(\ell_k(b)/T_{\tau_k})},
\qquad
\bm z_{\bar Q}
=
\operatorname{col}_{q_k\in\bar Q}\bm p_k.
\end{aligned}
\label{eq:main_probabilities}
\end{equation}
The scalar temperature $T_\tau$ is fitted by categorical negative
log-likelihood on the calibration split and then frozen. One question
evaluation scores every candidate in $\mathcal Y_{\tau_k}$ in a single
batch, yielding the full distribution $\bm p_k$ rather than a top-$r$
approximation. The visual encoding of $I$ is computed once and reused
across all $B$ evaluations.

\subsection{Residual Geometry and Question Design}
\label{sec:code_design}
On the held-out calibration split, the compiler provides the true
feasible code $\bm c^{(n)}_{\bar Q}$ for each role-aligned observation
$\bm z^{(n)}_{\bar Q}$. Their difference is the residual
$\bm r^{(n)}_{\bar Q}=\bm z^{(n)}_{\bar Q}-
\bm c^{(n)}_{\bar Q}$. We estimate covariance only among samples with
the same ordered role signature, avoiding any mix of incompatible roles
or answer alphabets. Let $S_{\bar Q}$ be the centered residual
covariance, $D_{\bar Q}$ its dimension, and $N_{\bar Q}$ the number of
aligned samples. We apply identity-target Ledoit--Wolf
shrinkage~\citep{ledoit2004well} with a deterministic
$1/N_{\bar Q}$ floor:
\begin{equation}
\begin{aligned}
\alpha_{\bar Q}
&=
\max\{\alpha_{\mathrm{LW}},N_{\bar Q}^{-1}\},
\qquad
\mu_{\bar Q}
=
\frac{\operatorname{tr}(S_{\bar Q})}{D_{\bar Q}},\\
\widetilde\Sigma_{\bar Q}
&=
(1-\alpha_{\bar Q})S_{\bar Q}
+\alpha_{\bar Q}\mu_{\bar Q}I,
\qquad
W_{\bar Q}
=
\widetilde\Sigma_{\bar Q}^{-1/2}.
\end{aligned}
\label{eq:main_whitening}
\end{equation}
When $\mu_{\bar Q}>0$, positive shrinkage removes the simplex null
directions and makes $\widetilde\Sigma_{\bar Q}$ invertible. {Signatures with fewer than two complete calibration samples or
zero residual variance trigger the target-only fallback.}

For a candidate question set, QCV measures the minimum whitened distance
between distinct target-answer classes:
\begin{equation}
d_{\mathrm{tar}}(\bar Q)
=
\min_{y\neq y'}
\min_{\substack{
\bm c\in\mathcal C_{\bar Q}(y)\\
\bm c'\in\mathcal C_{\bar Q}(y')
}}
\left\lVert
W_{\bar Q}(\bm c-\bm c')
\right\rVert_2.
\label{eq:main_target_distance}
\end{equation}
A large $d_{\mathrm{tar}}$ means that even the closest target classes
remain separated after unreliable or correlated directions are
downweighted. Under budget $B$, QCV selects $B-1$ auxiliaries by solving
\begin{equation}
\max_{\substack{
Q\subseteq\mathcal P(u)\\
|Q|=B-1
}}
d_{\mathrm{tar}}\bigl(\{q_0\}\cup Q\bigr).
\label{eq:main_subset_design}
\end{equation}
QCV does not assume this objective is submodular. {Starting with the target, QCV adds the valid question that
maximizes the resulting $d_{\mathrm{tar}}$ at each of $B-1$ steps.
Ties favor the smallest template index.}

\subsection{Feasible Projection Decoding}
\label{sec:projection_decoder}
After scoring all $B$ questions, QCV evaluates each feasible codeword in
the same residual geometry:
\begin{equation}
\mathcal E_{\bar Q}(\bm c;\bm z_{\bar Q})
=
\left\lVert
W_{\bar Q}(\bm z_{\bar Q}-\bm c)
\right\rVert_2^2.
\label{eq:main_energy}
\end{equation}
This Mahalanobis projection downweights correlated and unreliable
directions. Under a local Gaussian approximation, it is equivalent to
generalized least-squares maximum likelihood, although decoding does not
require exactly Gaussian residuals. The target prediction is
\begin{equation}
\hat y_0
=
\arg\min_{y\in\mathcal Y_{\tau_0}}
\min_{\bm c\in\mathcal C_{\bar Q}(y)}
\mathcal E_{\bar Q}(\bm c;\bm z_{\bar Q}).
\label{eq:main_target_decoder}
\end{equation}
The decoder therefore combines evidence from all question types before
choosing the target class. {We discard duplicate codewords and empty classes and resolve ties
in canonical answer order. The margin $m$ is the second-lowest
class energy minus the lowest.}

\begin{table*}[!t]
\centering
\scriptsize
\renewcommand{\arraystretch}{0.92}
\setlength{\tabcolsep}{7.5pt}
\resizebox{\textwidth}{!}{
\begin{tabular}{llcccc}
\toprule
\rowcolor{TableHeaderGray}
Method
& VLM / LLM backbone
& CLEVR
& GQA
& ChartQA
& Avg. \\
\midrule

\rowcolor{TableGroupGray}
\multicolumn{6}{l}{
\tablegrouplabel{{Frozen-backbone comparison}}
} \\

Repeated target
& Qwen2.5-VL-7B / Qwen2.5-7B
& 89.1 & 68.2 & {75.5} & {77.6} \\

Self-Consistency~\cite{wang2023selfconsistency}
& Qwen2.5-VL-7B / Qwen2.5-7B
& 89.6 & 68.7 & {80.1} & {79.5} \\

Best-of-$N$~\cite{lin2025multimodalthoughtscaling}
& Qwen2.5-VL-7B / Qwen2.5-7B
& 90.1 & 69.3 & {58.4} & {72.6} \\

Beam Search~\cite{lin2025multimodalthoughtscaling}
& Qwen2.5-VL-7B / Qwen2.5-7B
& 90.4 & 69.6 & {70.9} & {77.0} \\

MCTS~\cite{lin2025multimodalthoughtscaling}
& Qwen2.5-VL-7B / Qwen2.5-7B
& 90.6 & 69.8 & {72.8} & {77.7} \\

Least-to-Most~\cite{zhou2023leasttomost}
& Qwen2.5-VL-7B / Qwen2.5-7B
& 89.9 & 69.2 & {71.0} & {76.7} \\

Visual question decomposition~\cite{zhang2024visualquestiondecomposition}
& Qwen2.5-VL-7B / Qwen2.5-7B
& 90.2 & 69.5 & {62.5} & {74.1} \\

Implication projection~\cite{tasconmorales2023logicalimplications}
& Qwen2.5-VL-7B / Qwen2.5-7B
& 90.8 & 69.9 & {84.5} & {81.7} \\

\addlinespace[1.2pt]
\rowcolor{TableGroupGray}
\multicolumn{6}{l}{
\tablegrouplabel{QCV selection and decoding controls}
} \\

Fixed related probes
& Qwen2.5-VL-7B / Qwen2.5-7B
& 91.3 & 70.6 & {83.2} & {81.7} \\

Random-QCV
& Qwen2.5-VL-7B / Qwen2.5-7B
& 91.1 & 70.4 & {83.1} & {81.5} \\

Reliability-QCV
& Qwen2.5-VL-7B / Qwen2.5-7B
& 91.6 & 70.9 & {82.6} & {81.7} \\

Diagonal-QCV
& Qwen2.5-VL-7B / Qwen2.5-7B
& 92.4 & 71.8 & {83.3} & {82.5} \\

\rowcolor{TableOursGray}
\textbf{QCV (ours)}
& {Qwen2.5-VL-7B-Instruct}
& {97.0}
& {85.5}
& {84.1}
& {88.9} \\

\addlinespace[1.2pt]
\rowcolor{TableGroupGray}
\multicolumn{6}{l}{
\tablegrouplabel{Transfer across VLM families}
} \\

Target-only
& LLaVA-OneVision-7B / Qwen2-7B
& 86.9 & 65.5 & {66.8} & {73.1} \\

\rowcolor{TableOursGray}
\textbf{QCV (ours)}
& LLaVA-OneVision-7B / Qwen2-7B
& \textbf{91.9}
& \textbf{70.5}
& {\textbf{69.5}}
& {\textbf{77.3}} \\

\addlinespace

Target-only
& InternVL3-8B / Qwen2.5-7B
& 89.5 & 69.4 & {73.9} & {77.6} \\

\rowcolor{TableOursGray}
\textbf{QCV (ours)}
& InternVL3-8B / Qwen2.5-7B
& \textbf{94.3}
& \textbf{73.9}
& {\textbf{74.3}}
& {\textbf{80.8}} \\

\bottomrule
\end{tabular}
}
\caption{
Main accuracy results (\%) under the default budget $B=5$.
{All rows share the ChartQA subset. QCV on Qwen uses separate CLEVR and GQA samples.}
Overall accuracy includes the predefined target-only fallback on
uncovered examples.
}
\label{tab:main_accuracy}
\end{table*}

\subsection{Deterministic Correction Condition}
\label{sec:correction_condition}
Let $\bm c^\star\in\mathcal C_{\bar Q}(y^\star)$ be the true codeword
and write $\bm z_{\bar Q}=\bm c^\star+\bm\varepsilon$. For the
positive-definite transform $W_{\bar Q}$ used by the decoder, if
$d_{\mathrm{tar}}(\bar Q)>0$ and
\begin{equation}
\left\lVert W_{\bar Q}\bm\varepsilon\right\rVert_2
<
\frac{1}{2}d_{\mathrm{tar}}(\bar Q),
\label{eq:main_correction_condition}
\end{equation}
then Eq.~\eqref{eq:main_target_decoder} returns
$\hat y_0=y^\star$. This is a deterministic sufficient condition in the
estimated geometry, not a probabilistic guarantee on VLM errors.
{In whitened space, $\bm c^\star$ lies at distance
$r=\lVert W_{\bar Q}\bm\varepsilon\rVert_2$ from the observation.
By the triangle inequality, every codeword in a wrong class lies
at distance at least $d_{\mathrm{tar}}-r>r$.}

\subsection{Inference Protocol}
\label{sec:inference_protocol}
For a covered instance {under the full-budget protocol,}
QCV compiles the candidate pool, runs exactly
$B-1$ greedy selection steps, scores the target and auxiliaries in
exactly $B$ complete-alphabet passes, and applies
Eq.~\eqref{eq:main_target_decoder}. Coverage requires a successful
compilation, at least $B-1$ valid auxiliaries, and a positive-definite
calibrated covariance for every required role signature. Otherwise,
QCV uses the single target-only fallback $\arg\max_y\bm p_0[y]$; it
does not invoke self-consistency, early stopping, a learned verifier, or
another decoder. We report coverage, covered-subset accuracy, and
overall accuracy separately.

\section{Experiments}
\label{sec:experiments}

\subsection{Evaluation Questions and Setup}
\label{sec:experimental_setup}
Our experiments address four questions: \textbf{Q1:} Does QCV improve
accuracy across benchmarks and frozen VLM backbones?
\textbf{Q2:} Is QCV compute-efficient relative to standard
inference-time scaling? \textbf{Q3:} How often does QCV correct an
error or introduce one? \textbf{Q4:} When does
correction succeed geometrically, and how does it change with the
test-time budget?

We evaluate QCV on fixed subsets of
CLEVR~\cite{johnson2017clevr}, GQA Balanced~\cite{hudson2019gqa},
and ChartQA~\cite{masry2022chartqa}. The {efficiency
and failure-geometry studies} also include
AGQA-Decomp~\cite{gandhi2022agqadecomp}.
The compiler and VLM never receive benchmark annotations at test time.
Overall accuracy is the primary endpoint, with coverage and
covered-subset accuracy reported separately. We also measure
correction behavior, failure geometry, and efficiency.

For QCV on Qwen2.5-VL-7B, Tables~\ref{tab:main_accuracy}
and~\ref{tab:main_correction} use 5,000 validation questions each
from CLEVR and GQA Balanced and 1,397 ChartQA test questions.
Table~\ref{tab:main_accuracy} averages {three benchmark
scores}, weighting the human (766) and augmented (631) ChartQA
splits equally. We use exact match except for numeric ChartQA
answers, which allow 5\% relative error. For these QCV results,
$B=5$ is an upper bound. We count {four- and
five-question sets} as covered and use target-only decoding otherwise.

We compare target-only and repeated-target decoding,
Self-Consistency~\cite{wang2023selfconsistency},
Best-of-$N$/Beam/MCTS~\cite{lin2025multimodalthoughtscaling},
Least-to-Most~\cite{zhou2023leasttomost}, visual question
decomposition~\cite{zhang2024visualquestiondecomposition},
implication projection~\cite{tasconmorales2023logicalimplications},
and QCV controls.
The controls use a fixed probe order, sample valid sets uniformly,
rank roles by calibration accuracy, or remove cross-question
covariance blocks. Methods using learned verifiers, additional training, or benchmark
graphs are excluded. We test frozen Qwen2.5-VL,
LLaVA-OneVision, and InternVL3 models, using $B=5$ by default and
$B\in\{3,5,7,9\}$ for budget curves.

On ChartQA, our seven generation baselines each use five
zero-shot calls to Qwen2.5-VL-7B-Instruct. We count unparsed answers
as errors and average stochastic methods over three seeds.
Reliability-QCV estimates role accuracy on 5,000 training questions.
QCV's budget {excludes candidate generation}.

\subsection{Q1: Accuracy and Transfer}
\label{sec:accuracy_transfer}

On Qwen2.5-VL-7B, QCV reaches {88.9\%} macro-average
accuracy (Table~\ref{tab:main_accuracy}). Since CLEVR and GQA
samples differ across rows, we compare QCV with target-only
decoding on the same questions. Macro accuracy rises from
88.775\% to 88.852\%, a change of {$+0.077$ percentage
points}. The 95\% confidence interval {$[-0.18,+0.33]$}
includes zero. We use the 2.5th and 97.5th percentiles of 10,000
paired bootstrap estimates, resampling images within each
benchmark and ChartQA split.

On the shared ChartQA subset, implication projection scores
{84.5\%} and QCV scores {84.1\%}.
In the transfer rows, macro accuracy rises from 73.1\% to
77.3\% on LLaVA-OneVision-7B ({$+4.2$} points) and
from 77.6\% to 80.8\% on InternVL3-8B ({$+3.2$} points).

\takeawaybox{The largest gains occur on the two transfer models.
On Qwen, the gain on GQA is partly offset by the decline on
ChartQA.}

\subsection{Q2: Compute Efficiency}
\label{sec:compute_efficiency}

Table~\ref{tab:main_efficiency} compares methods
at matched compute in the {separate four-task study}. At approximately
$18.9\times10^{12}$ FLOPs per example, QCV improves accuracy by $2.6$
points over compute-matched MCTS while reducing median latency from
$1.69$ to $1.12$ seconds. Even nominal MCTS reaches only $76.8$
accuracy while using $5.4\times$ more FLOPs and $10.6\times$ greater
median latency. For compute matching, we use the largest
configuration of each baseline within QCV's per-example FLOP
budget, counting all generated and scored tokens.

\vspace{0.2\baselineskip}
\takeawaybox{QCV improves accuracy by 2.6 points over compute-matched
MCTS while cutting median latency by about one third; extra search
computation is therefore not the source of its gain.}

\begin{table}[!t]
\centering
\small
\renewcommand{\arraystretch}{1.08}
\resizebox{\columnwidth}{!}{%
\begin{tabular}{@{}lrrr@{}}
\toprule
\rowcolor{TableHeaderGray}
Method & FLOPs $\downarrow$ & Latency $\downarrow$ & Acc. $\uparrow$ \\
\midrule
Self-Consistency & 18.6 & 1.54 & 74.8 \\
Best-of-$N$      & 18.7 & 1.67 & 75.4 \\
MCTS             & 18.8 & 1.69 & 75.8 \\
\rowcolor{TableOursGray}
\textbf{QCV (ours)}
& $18.9_{\scriptscriptstyle(+0.1)}$
& $\mathbf{1.12}_{\scriptscriptstyle(-0.57)}$
& $\mathbf{78.4}_{\scriptscriptstyle(+2.6)}$ \\
\bottomrule
\end{tabular}%
}
\caption{\textbf{Compute-matched efficiency at $B=5$} on
Qwen2.5-VL-7B. FLOPs are measured per example in $10^{12}$ and latency
is the median in seconds on one A100 40GB. Small subscripts in the QCV
row denote absolute differences from compute-matched MCTS.}
\label{tab:main_efficiency}
\end{table}

\begin{table}[!t]
\centering
\scriptsize
\renewcommand{\arraystretch}{1.12}
\setlength{\tabcolsep}{2.45pt}
\resizebox{\columnwidth}{!}{%
\begin{tabular}{lccccc}
\toprule
\rowcolor{TableHeaderGray}
Method
& $\mathrm{Acc}_{\mathrm{all}}\uparrow$
& $\mathrm{Cov.}\uparrow$
& $\mathrm{Acc}_{\mathrm{cov}}\uparrow$
& Corrupt.\ $\downarrow$
& Err.\ AUROC $\uparrow$ \\
\midrule

\rowcolor{TableGroupGray}
\multicolumn{6}{l}{\tablegrouplabel{Frozen-backbone inference baselines}} \\

Repeated target
& 74.2 & 100.0 & {74.2}
& 1.7
& 59.0 \\

Self-Consistency
& 74.8 & 100.0 & {74.8}
& 3.0
& 66.9 \\

Best-of-$N$
& 75.4 & 100.0 & {75.4}
& 3.9
& 69.6 \\

MCTS
& 75.8 & 100.0 & {75.8}
& 4.2
& 70.2 \\

\parbox[c]{65pt}{\raggedright Visual question\newline decomposition}
& 75.5 & 100.0 & {75.5}
& 4.2
& 72.5 \\

Implication projection
& 75.9 & 100.0 & {75.9}
& 3.1
& 74.9 \\

\addlinespace[1.2pt]
\rowcolor{TableGroupGray}
\multicolumn{6}{l}{\tablegrouplabel{QCV selection and decoding controls}} \\

Fixed related probes
& 76.6 & 91.8 & 77.9
& 4.1
& 76.3 \\

Random-QCV
& 76.6 & 92.2 & 77.9
& 3.9
& 77.2 \\

Diagonal-QCV
& 77.5 & 89.7 & 79.4
& 3.8
& {77.5} \\

\rowcolor{TableOursGray}
\textbf{QCV (ours)}
& {90.3}
& {81.3}
& {88.3}
& {0.5}
& {78.7} \\

\bottomrule
\end{tabular}%
}
\caption{
Accuracy, coverage, corruption, and error detection on the
Qwen2.5-VL-7B backbone at $B=5$.
For QCV ({$n=11{,}397$}), $-m$ scores initial errors on
{6,153 full sets}.
Corruption is the fraction of initially correct answers that become incorrect.
All values are percentages.
}
\label{tab:main_correction}
\end{table}

\subsection{Q3: Error Correction and Corruption}
\label{sec:correction_analysis}

Across 11,397 questions, QCV corrects {5.9\%} of
initial errors (67 of 1,128) while corrupting {0.5\%}
of initially correct answers (50 of 10,269). Pooling all questions
gives {90.3\%} accuracy (10,286 correct) in
Table~\ref{tab:main_correction}. Giving each benchmark equal weight
yields 88.9\% in Table~\ref{tab:main_accuracy}.

Non-compiler baselines have full coverage, so their covered
accuracy equals overall accuracy. QCV uses joint decoding on
9,263 questions ({81.3\%}) and answers 8,175 of them
correctly ({88.3\%}). On the 6,153 questions with
all five observations, the score $-m$ detects initial errors with
an AUROC of {78.7\%}.

\begin{figure*}[!t]
\centering
\includegraphics[width=0.99\textwidth]
{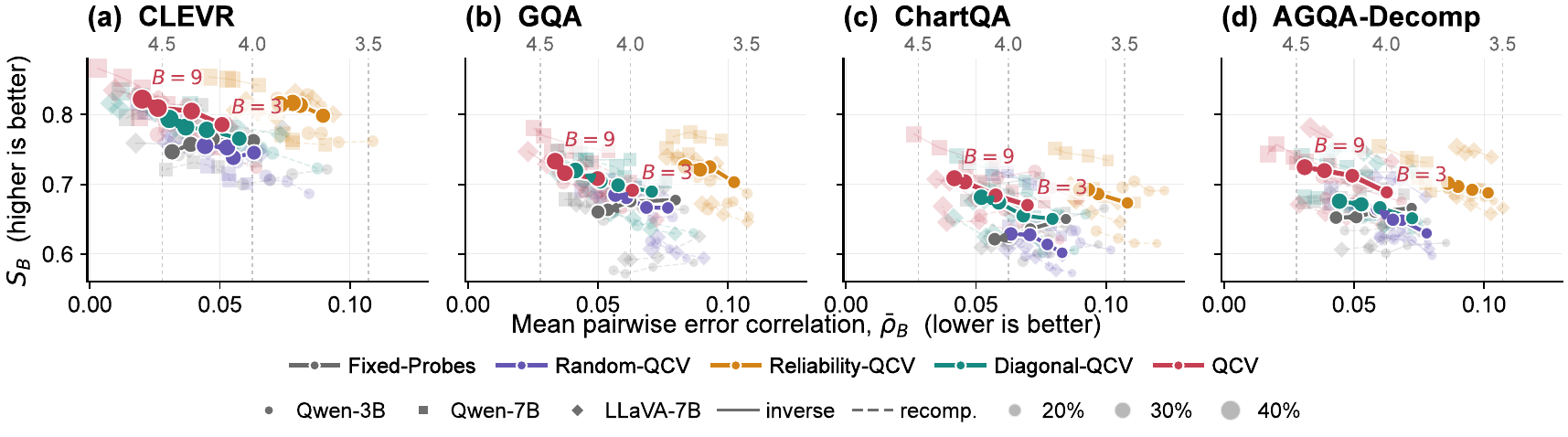}
\setcounter{figure}{4}
\caption{\textbf{Failure-geometry phase portraits across test-time
budgets.} Thin paths are backbone--relation-family configurations and
haloed paths are dataset medians; arrows indicate
$B=3\rightarrow5\rightarrow7\rightarrow9$, with QCV endpoints
labeled. Bubble area encodes correction rate. Gray guides show
$B_{\mathrm{eff}}$ at $B=5$ as a common reference; each observation
uses its own budget when computing $B_{\mathrm{eff}}$. The preferred
region is upper-left.}
\label{fig:m1_failure_phase}
\end{figure*}
\setcounter{figure}{3}

\takeawaybox{QCV answers {17 more questions} correctly
overall, with 20 more on GQA, three fewer on ChartQA, and no change
on CLEVR.}

\raggedbottom
\subsection{Q4: Geometric Conditions and Budget Scaling}
\label{sec:geometric_analysis}

\paragraph{Target-separation condition.}
\label{sec:mech_target_separation}

\begin{figure}[!t]
\centering
\includegraphics[width=\columnwidth]
{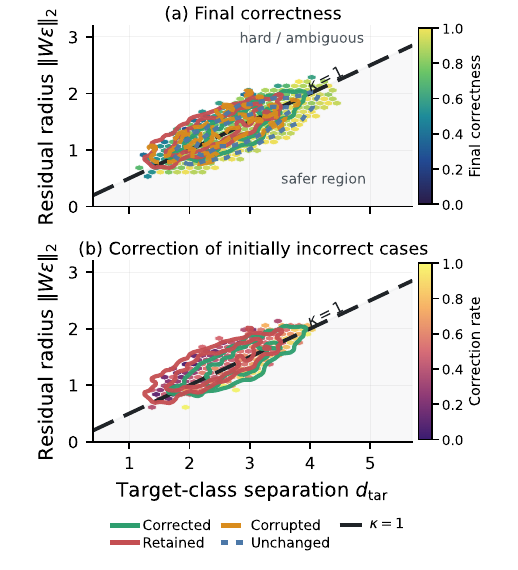}
\caption{\textbf{Target separation and empirical correction geometry.}
Hexagons bin examples by target separation and whitened residual radius;
the dashed line marks $\kappa=1$. Heatmaps report final correctness
(top) and correction of initial errors (bottom), with outcome contours
overlaid.}
\label{fig:m2_target_separation}
\end{figure}

We run a separate $B=5$ diagnostic audit on 9,600 examples spanning
Qwen2.5-VL-3B, Qwen2.5-VL-7B, and LLaVA-OneVision-7B
on the four benchmarks (800 examples per model and benchmark).
For target-class separation
$d_{\mathrm{tar}}$ and whitened residual radius
$r=\lVert W\epsilon\rVert_2$, define
$\kappa=2r/d_{\mathrm{tar}}$. Figure~\ref{fig:m2_target_separation}
shows monotonic degradation across the reference boundary: final
correctness falls from 94.0\% for $\kappa<0.8$ to 57.0\% for
$\kappa\geq1.2$, while correction of initial errors falls from 77.5\%
to 28.6\%. Corruption is rare (178 examples; 2.9\% of initially
correct predictions) and concentrates near or above the boundary.

\takeawaybox{The normalized margin $\kappa$ cleanly organizes correction
outcomes: target classes must be well separated relative to residual
uncertainty. The theoretical boundary is therefore an informative
empirical diagnostic.}

\setcounter{figure}{5}

\paragraph{Scaling across test-time budgets.}
\label{sec:mech_failure_geometry}

We run a second balanced audit over 24
backbone--dataset--relation-family configurations, with 320 covered
targets per configuration, five selection methods, and
$B\in\{3,5,7,9\}$. Figure~\ref{fig:m1_failure_phase} shows that QCV
moves toward lower cross-question error correlation and greater
survival of correct auxiliary evidence as the budget grows. Its median
$(\bar\rho_B,S_B,B_{\mathrm{eff}},\mathrm{CorrectionRate})$ changes
from $(0.063,0.703,2.66,22.8\%)$ at $B=3$ to
$(0.031,0.741,7.23,32.5\%)$ at $B=9$. At $B=9$, relative to fixed
probes, QCV lowers $\bar\rho_B$ by 0.016, raises $S_B$ by 7.0 points,
adds 0.67 effective measurements, and improves correction by 10.2
points. Across all 480 configuration--method--budget cells, correction
is associated negatively with $\bar\rho_B$ ($r_s=-0.673$) and
positively with $S_B$ ($r_s=0.765$) and $B_{\mathrm{eff}}$
($r_s=0.612$).

\takeawaybox{The effective budget matters more than the nominal budget.
As QCV adds less-correlated questions that preserve correct evidence,
both effective measurement count and correction improve.}

\section{Conclusion}
\label{sec:conclusion}

QCV addresses shared visual errors during multimodal test-time scaling by
reallocating a fixed budget to relation-linked questions and combining
calibrated evidence through covariance-aware selection and feasible-code
decoding, with the VLM frozen. {On Qwen2.5-VL-7B,
QCV reaches 88.9\% macro accuracy across three benchmarks. The
paired change of $+0.08$ percentage points has a 95\% confidence
interval that includes zero. The gains on LLaVA-OneVision and
InternVL3 are larger. Separate diagnostic studies link successful
correction to greater target-class separation relative to whitened
residual uncertainty.} More broadly, observation structure and
dependence are first-class design choices for inference-time scaling, not
by-products of repeated sampling. Future work can extend question codes to
open-ended answers and adaptive relation libraries while retaining
calibration, coverage, and compute accounting.

\nocite{lu2024mathvista,min2026perceval,liao2024alignaggregate}
\bibliography{aaai2027}

\clearpage
\appendix
\raggedbottom
\setcounter{secnumdepth}{2}


\newcommand{\appendixroadmapentry}[2]{%
  \noindent
  \textcolor{TableSquareGray}{\raisebox{0.2ex}{\rule{0.55ex}{0.55ex}}}%
  \hspace{0.45em}#1\dotfill
  \textcolor{BudgetGray}{p.~\pageref{#2}}\par
}

\twocolumn[
\begin{minipage}{\textwidth}
\centering
\begingroup
\setlength{\fboxsep}{7pt}
\setlength{\fboxrule}{0.35pt}
\noindent
\textbf{\large Questions as Codes: Correcting Multimodal Reasoning at Test Time}\par
\textbf{\Large Appendix Roadmap}\par
\vspace{0.8em}
\fcolorbox{TableSquareGray}{TableGroupGray}{%
\begin{minipage}[t][0.205\textheight][t]{0.285\textwidth}
\small
\textcolor{BudgetTeal}{\rule{1.5em}{0.34ex}}\hspace{0.5em}%
\textbf{\ref{app:technical_details}\quad Technical Details}\par
\vspace{0.55em}\scriptsize
\appendixroadmapentry{Typed constraint compiler}{app:compiler}
\appendixroadmapentry{Answer probabilities}{app:probabilities}
\appendixroadmapentry{Residual covariance}{app:covariance}
\appendixroadmapentry{Greedy selection}{app:selection}
\appendixroadmapentry{Projection decoder}{app:decoder}
\appendixroadmapentry{Correction proof}{app:proof}
\appendixroadmapentry{Coverage and fallback}{app:coverage}
\appendixroadmapentry{Complexity and budgets}{app:complexity}
\end{minipage}}%
\hfill
\fcolorbox{TableSquareGray}{TableGroupGray}{%
\begin{minipage}[t][0.205\textheight][t]{0.285\textwidth}
\small
\textcolor{BudgetOrange}{\rule{1.5em}{0.34ex}}\hspace{0.5em}%
\textbf{\ref{app:experimental_details}\quad Experimental Details}\par
\vspace{0.55em}\scriptsize
\appendixroadmapentry{Preliminary-study protocol}{app:preliminary_details}
\appendixroadmapentry{Evaluation splits}{app:benchmark_splits}
\appendixroadmapentry{Metrics}{app:metrics}
\appendixroadmapentry{Baseline instantiations}{app:baseline_details}
\appendixroadmapentry{Resource matching}{app:resource_matching}
\appendixroadmapentry{Backbones and inference}{app:implementation_details}
\appendixroadmapentry{Statistical testing}{app:statistics}
\end{minipage}}%
\hfill
\fcolorbox{TableSquareGray}{TableGroupGray}{%
\begin{minipage}[t][0.205\textheight][t]{0.285\textwidth}
\small
\textcolor{BudgetTeal}{\rule{1.5em}{0.34ex}}\hspace{0.5em}%
\textbf{\ref{app:additional_results}\quad Additional Results}\par
\vspace{0.55em}\scriptsize
\appendixroadmapentry{Failure-geometry audit}{app:mech_failure_geometry}
\appendixroadmapentry{Target-separation audit}{app:mech_target_separation}
\appendixroadmapentry{Budget and resources}{app:budget_resources}
\appendixroadmapentry{Component analysis}{app:complete_ablation}
\appendixroadmapentry{Paired significance}{app:additional_statistics}
\appendixroadmapentry{Benchmark metrics}{app:benchmark_specific_results}
\appendixroadmapentry{MathVista and supervision}{app:mathvista_extra_supervision}
\appendixroadmapentry{Cross-backbone audit}{app:cross_backbone_audit}
\end{minipage}}
\endgroup
\end{minipage}
\vspace{1.0em}
]

\section{Technical Details}
\label{app:technical_details}
\subsection{Typed Constraint Compiler}
\label{app:compiler}

\subsubsection{Test-Time Information Boundary}
The compiler is a deterministic program that receives the target question $q_0$ and a task identifier selecting a frozen grammar. The image bypasses the compiler and is supplied only to the VLM scorer. Table~\ref{tab:compiler_access} states the complete information boundary.

\begin{table}[b]
\centering
\small
\begin{tabular}{@{}p{0.66\columnwidth}p{0.25\columnwidth}@{}}
\toprule
Information & Test-time access\\
\midrule
Target question text and task identifier & Yes\\
Frozen grammar, role vocabulary, and answer alphabets & Yes\\
Image pixels or visual features & No\\
Benchmark question programs & No\\
Ground-truth scene graphs or object attributes & No\\
Ground-truth table cells or chart values & No\\
Ground-truth event times or relation graphs & No\\
Target or auxiliary answer labels & No\\
\bottomrule
\end{tabular}
\caption{The compiler's test-time information boundary. Calibration labels are used only offline to fit temperatures and residual covariances.}
\label{tab:compiler_access}
\end{table}

The grammar normalizes punctuation and number formatting, matches the question against one typed template, and extracts entity phrases through template slots. A match is accepted only when it is unique. Each accepted template deterministically instantiates an ordered list of auxiliary templates; no learned parser, free-form question generator, or image-conditioned proposal model is used. Generated questions are deduplicated by normalized text while retaining the smallest template index.

\subsubsection{Core Role and Constraint Library}
The frozen library contains the three schema families in Table~\ref{tab:constraint_library}. A task activates a fixed subset of these families before evaluation.

\begin{table*}[t]
\centering
\small
\begin{tabular}{@{}p{0.20\textwidth}p{0.27\textwidth}p{0.43\textwidth}@{}}
\toprule
Schema family & Canonical roles & Feasibility predicates\\
\midrule
Set and count
& target count, complement count, total count, existence
& $n(A)+n(\bar A)=n(U)$ and $\operatorname{Exists}(A)=\mathbf 1[n(A)>0]$\\
Spatial inverse
& $r(A,B)$ and $r^{-1}(B,A)$
& $\operatorname{Left}(A,B)=\operatorname{Right}(B,A)$, with the analogous fixed inverse map for every task relation\\
Numeric recomposition
& first value, second value, signed difference
& $d_{AB}=v_A-v_B$ after canonical task-level rounding\\
\bottomrule
\end{tabular}
\caption{The fixed typed constraint library used by the core method. The compiler instantiates question text and variables, while feasibility is evaluated entirely in answer space.}
\label{tab:constraint_library}
\end{table*}

Categorical and Boolean alphabets are fixed by the task specification. A numerical task fixes a closed range and decimal precision before evaluation; its alphabet is the resulting finite grid after canonical string normalization. Difference-role alphabets are the deterministic closure of that grid under subtraction, clipped to the task's declared answer range. Test-image values never affect these alphabets. All numerical coordinates remain categorical one-hot blocks; the predicates in Table~\ref{tab:constraint_library} carry their order and arithmetic structure.

\subsubsection{Validity Checks and Candidate Order}
A compiled instance passes validation if: (i) exactly one target schema matches; (ii) every slot has the required type; (iii) each emitted role has a nonempty fixed alphabet; (iv) every constraint is executable on the Cartesian answer product; (v) the feasible code is nonempty; and (vi) every generated question has a unique canonical role and template index. Invalid candidates are discarded before $\mathcal P(u)$ is formed. The remaining pool is ordered by template index and then by normalized question text. This order controls every downstream tie.

\subsection{Answer Probability Extraction}
\label{app:probabilities}

For each role, every answer has one canonical textual form. The tokenizer is applied without the prompt prefix; special padding tokens and the end-of-answer token are excluded from $L(a)$. All answer strings in $\mathcal Y_{\tau_k}$ are teacher-forced in one padded batch with a shared image representation and prompt prefix. The mean token log-probability in Eq.~\eqref{eq:main_probabilities} removes the deterministic preference for shorter textual forms.

For each role $\tau$, the temperature is fitted once on the calibration split:
\begin{equation}
T_\tau
=
\arg\min_{T>0}
-\sum_{n:\tau\ {\rm observed}}
\log
\frac{\exp(\ell^{(n)}(y^{(n)})/T)}
{\sum_{a\in\mathcal Y_\tau}\exp(\ell^{(n)}(a)/T)}.
\label{eq:app_temperature}
\end{equation}
The one-dimensional objective is solved to numerical convergence and the resulting value is frozen. Because every candidate is explicitly scored, malformed free-text output and missing probability mass do not arise. The target-only fallback uses the same calibrated distribution and returns the first canonical answer attaining $\max_y\bm p_0[y]$.

\subsection{Role-Aligned Residual Covariance}
\label{app:covariance}

\subsubsection{Canonical Signatures}
For an ordered question set $\bar Q$, define its role signature as $\rho(\bar Q)=(\tau_k)_{q_k\in\bar Q}$, with the target first and auxiliaries sorted by compiler template index. A calibration sample contributes to $\rho$ only when its compiler instantiates every role in the signature with the same canonical alphabets. Entity names and surface strings can differ because they do not index covariance coordinates.

Let $\mathcal D_\rho$ be the resulting complete-case calibration subset and $N_\rho=|\mathcal D_\rho|$. For each $n\in\mathcal D_\rho$, the answer labels determine a feasible one-hot code $\bm c_\rho^{(n)}$, and the scorer produces $\bm z_\rho^{(n)}$. With $\bm r_\rho^{(n)}=\bm z_\rho^{(n)}-\bm c_\rho^{(n)}$ and mean $\bar{\bm r}_\rho$, the empirical covariance is
\begin{equation}
S_\rho
=
\frac{1}{N_\rho}
\sum_{n\in\mathcal D_\rho}
\left(\bm r_\rho^{(n)}-\bar{\bm r}_\rho\right)
\left(\bm r_\rho^{(n)}-\bar{\bm r}_\rho\right)^\top.
\label{eq:app_sample_covariance}
\end{equation}
The off-diagonal role-pair blocks are therefore estimated only from calibration instances in which both roles co-occur. No padding, zero imputation, or covariance between incompatible signatures is used.

\subsubsection{Shrinkage and Positive Definiteness}
Each probability residual block sums to zero, so $S_\rho$ contains deterministic simplex null directions. We use the identity-target estimator of Ledoit and Wolf~\citep{ledoit2004well}. Let $\bm x_n=\bm r_\rho^{(n)}-\bar{\bm r}_\rho$, so that $S_\rho=N_\rho^{-1}\sum_n\bm x_n\bm x_n^\top$, and define
\begin{align}
\delta_\rho
&=
\frac{\lVert S_\rho-\mu_\rho I\rVert_F^2}{D_\rho},
\nonumber\\
\beta_\rho
&=
\frac{
N_\rho^{-1}\sum_n\lVert\bm x_n\rVert_2^4
-\lVert S_\rho\rVert_F^2
}{
D_\rho N_\rho
},\nonumber\\
\alpha_{\mathrm{LW}}
&=
\begin{cases}
\left[\beta_\rho/\delta_\rho\right]_{[0,1]},&\delta_\rho>0,\\
0,&\delta_\rho=0.
\end{cases}
\label{eq:appendix_lw}
\end{align}
Here $[x]_{[0,1]}=\min\{1,\max\{0,x\}\}$. No validation-set tuning is used. We then apply the deterministic finite-sample floor $\alpha_\rho=\max\{\alpha_{\mathrm{LW}},1/N_\rho\}$ from Eq.~\eqref{eq:main_whitening}. When $N_\rho\ge2$ and $\mu_\rho=\operatorname{tr}(S_\rho)/D_\rho>0$,
\begin{equation}
\lambda_{\min}(\widetilde\Sigma_\rho)
\ge
\alpha_\rho\mu_\rho
>
0,
\label{eq:app_pd}
\end{equation}
so the symmetric inverse square root exists and is computed by eigendecomposition. A signature with $N_\rho<2$ or $\mu_\rho=0$ is unsupported and triggers the coverage rule in Appendix~\ref{app:coverage}. Calibration and test examples are disjoint.

\subsection{Deterministic Greedy Selection}
\label{app:selection}

\begin{algorithm}[t]
\caption{Covariance-whitened greedy selection}
\label{alg:qcv_selection}
\begin{algorithmic}[1]
\REQUIRE Target $q_0$, ordered pool $\mathcal P(u)$, budget $B$
\STATE $Q\leftarrow\varnothing$
\FOR{$t=1,\ldots,B-1$}
    \STATE $q_{\rm best}\leftarrow\bot$, $s_{\rm best}\leftarrow-\infty$
    \FOR{each $q$ in compiler order over $\mathcal P(u)\setminus Q$}
        \STATE $R\leftarrow\{q_0\}\cup Q\cup\{q\}$
        \IF{the codebook and covariance for $R$ are supported}
            \STATE $s\leftarrow d_{\mathrm{tar}}(R)$
            \IF{$s>s_{\rm best}$ or $s=s_{\rm best}$ and $q$ has smaller index}
                \STATE $q_{\rm best}\leftarrow q$, $s_{\rm best}\leftarrow s$
            \ENDIF
        \ENDIF
    \ENDFOR
    \IF{$q_{\rm best}=\bot$}
        \STATE \textbf{return} uncovered
    \ENDIF
    \STATE $Q\leftarrow Q\cup\{q_{\rm best}\}$
\ENDFOR
\STATE \textbf{return} $Q$
\end{algorithmic}
\end{algorithm}

Algorithm~\ref{alg:qcv_selection} contains no accuracy weight, redundancy penalty, question cost, early stopping threshold, or learned reliability coefficient. The subset objective is not claimed to be submodular, and the greedy procedure has no approximation guarantee. The exact-search ablation enumerates all $\binom{M}{B-1}$ subsets whenever this number is at most $10^4$; otherwise the deterministic greedy output is used.

\subsection{Feasible Projection Decoder}
\label{app:decoder}

The compiler enumerates the Cartesian answer product in canonical order, evaluates every feasibility predicate, one-hot encodes valid tuples, and removes duplicate codewords. Target labels with empty classes are removed from the decoding alphabet during compilation. For each remaining target label, Eq.~\eqref{eq:main_target_decoder} minimizes over all codewords in its class. An exact tie between target energies is resolved by the fixed order of $\mathcal Y_{\tau_0}$.

Two quantities are reported for analysis and do not alter predictions. The target margin is the difference between the smallest competing target energy and the selected target energy:
\begin{equation}
m
=
\min_{y\neq\hat y_0}
\min_{\bm c\in\mathcal C_{\bar Q}(y)}
\mathcal E_{\bar Q}(\bm c;\bm z_{\bar Q})
-
\min_{\bm c\in\mathcal C_{\bar Q}(\hat y_0)}
\mathcal E_{\bar Q}(\bm c;\bm z_{\bar Q}).
\label{eq:app_margin}
\end{equation}
Let $\mathcal A_{\bar Q}$ contain the one-hot encodings of the full Cartesian answer product before constraints are applied. The constraint projection gap is
\begin{equation}
g
=
\min_{\bm c\in\mathcal C_{\bar Q}}
\mathcal E_{\bar Q}(\bm c;\bm z_{\bar Q})
-
\min_{\bm a\in\mathcal A_{\bar Q}}
\mathcal E_{\bar Q}(\bm a;\bm z_{\bar Q})
\ge0.
\label{eq:app_gap}
\end{equation}
Because $W_{\bar Q}$ contains off-diagonal cross-question blocks, the second term is the nearest \emph{unconstrained answer tuple}; it is not obtained by independently maximizing each answer block. No threshold on $m$ or $g$ changes the inference path.

\subsection{Proof of the Correction Condition}
\label{app:proof}

\paragraph{Proposition.}
Fix a positive-definite transform $W_{\bar Q}$ and use it in both Eqs.~\eqref{eq:main_target_distance} and~\eqref{eq:main_target_decoder}. Assume $\mathcal C_{\bar Q}(y^\star)\neq\varnothing$ and $d_{\mathrm{tar}}(\bar Q)>0$. If the true codeword $\bm c^\star\in\mathcal C_{\bar Q}(y^\star)$ and observation $\bm z_{\bar Q}=\bm c^\star+\bm\varepsilon$ satisfy Eq.~\eqref{eq:main_correction_condition}, then $\hat y_0=y^\star$.

\paragraph{Proof.}
For any codeword $\bm c'\in\mathcal C_{\bar Q}(y')$ with $y'\neq y^\star$, the triangle inequality and the definition of $d_{\mathrm{tar}}$ give
\begin{align}
\left\lVert W_{\bar Q}(\bm z_{\bar Q}-\bm c')\right\rVert_2
&=
\left\lVert
W_{\bar Q}(\bm c^\star-\bm c')
+W_{\bar Q}\bm\varepsilon
\right\rVert_2\nonumber\\
&\ge
\left\lVert W_{\bar Q}(\bm c^\star-\bm c')\right\rVert_2
-
\left\lVert W_{\bar Q}\bm\varepsilon\right\rVert_2\nonumber\\
&\ge
d_{\mathrm{tar}}(\bar Q)
-
\left\lVert W_{\bar Q}\bm\varepsilon\right\rVert_2\nonumber\\
&>
\left\lVert W_{\bar Q}\bm\varepsilon\right\rVert_2
=
\left\lVert W_{\bar Q}(\bm z_{\bar Q}-\bm c^\star)\right\rVert_2.
\label{eq:app_proof}
\end{align}
The target class has energy no greater than the energy of $\bm c^\star$, while every wrong class has strictly greater energy. Equation~\eqref{eq:main_target_decoder} therefore returns $y^\star$. The result is deterministic for the fitted metric and does not imply a distribution-free probability of correction.

\subsection{Coverage and Fallback}
\label{app:coverage}

Let $\mathfrak R_B(u)$ contain every ordered role signature formed by $q_0$ and at most $B-1$ questions from $\mathcal P(u)$. The QCV coverage set is
\begin{equation}
\begin{aligned}
\mathcal U_{\mathrm{QCV}}
=
\bigl\{
u:\;&|\mathcal P(u)|\ge B-1,\ 
\text{all compiler checks pass},\\
&N_\rho\ge2,\ \mu_\rho>0,\ 
\widetilde\Sigma_\rho\succ0
\quad\forall\rho\in\mathfrak R_B(u)
\bigr\}.
\end{aligned}
\label{eq:app_coverage}
\end{equation}
If $u\in\mathcal U_{\mathrm{QCV}}$, Algorithm~\ref{alg:qcv_selection} and the feasible projection decoder are executed. If $u\notin\mathcal U_{\mathrm{QCV}}$, the prediction is the target-only greedy answer $\arg\max_y\bm p_0[y]$. This is the only fallback. Results report $|\mathcal U_{\mathrm{QCV}}|/|\mathcal U|$, accuracy on $\mathcal U_{\mathrm{QCV}}$, accuracy on the uncovered complement, and overall accuracy.

\subsection{Complexity and Budget Matching}
\label{app:complexity}

Let $M=|\mathcal P(u)|$, let $D$ be the largest stacked code dimension considered during selection, let $C$ be the largest feasible codebook size, and let
\begin{equation}
Z
=
\max_R
\sum_{y\neq y'}
|\mathcal C_R(y)|\,|\mathcal C_R(y')|
\label{eq:app_cross_pairs}
\end{equation}
be the largest number of cross-target codeword pairs. Eigendecomposition costs $\mathcal O(D^3)$ for each evaluated subset, and direct whitened pair evaluation costs $\mathcal O(ZD^2)$. Deterministic greedy selection therefore costs $\mathcal O(BM(D^3+ZD^2))$ in the uncached worst case. Exact decoding costs $\mathcal O(CD^2)$. Codebook construction enumerates the finite Cartesian answer product and is performed before VLM inference.

The visual encoder is evaluated once per input and its representation is cached for the target and auxiliaries. QCV then performs exactly $B$ question-level decoder passes. Pass $k$ batches the complete alphabet $\mathcal Y_{\tau_k}$, so the exact number of scored answer tokens is
\begin{equation}
T_{\mathrm{score}}
=
\sum_{q_k\in\bar Q}
\sum_{a\in\mathcal Y_{\tau_k}}
L(a).
\label{eq:app_token_budget}
\end{equation}
Inference comparisons match one visual encoding and report $T_{\mathrm{score}}$, input tokens, total forward FLOPs, peak memory, and end-to-end latency in addition to $B$. A baseline configuration is admitted only when its measured forward FLOPs do not exceed the QCV budget for the same example; this prevents call counts from hiding unequal complete-alphabet scoring cost.

\section{Experimental Details}
\label{app:experimental_details}

\subsection{Preliminary Study Protocol and Detailed Results}
\label{app:preliminary_details}

\subsubsection{Configurations and Fixed Protocols}
We evaluate three frozen models---Qwen2.5-VL at 3B and 7B, and
LLaVA-OV-7B---on CLEVR, GQA, ChartQA, and AGQA-Decomp. CLEVR uses
count--complement and spatial inverse, while GQA uses existence--count and
spatial inverse. ChartQA uses value--difference and sum recomposition;
AGQA-Decomp uses temporal inverse and event-count--existence. The Cartesian
product of three models, four datasets, and two families gives 24
configurations. Each contains the same 320 target instances under both
protocols, yielding 7,680 targets in total.

For each configuration and budget $B\in\{3,5,7,9\}$, the target question is the
first measurement. The two protocols are:
\begin{itemize}
    \item \textbf{Repeated target:} query the unchanged target $B$ times.
    \item \textbf{Fixed related probes:} query the target once, then issue
    $B-1$ relation-specific probes in an order fixed before evaluation.
\end{itemize}
Probe templates are not selected using model accuracy, error correlation, or
instance-level statistics. Every answer is evaluated independently; no
majority vote, question selection, calibration geometry, or joint decoder is
used to alter the target prediction. The experiment therefore diagnoses
whether heterogeneous measurements contain complementary evidence rather than
measuring QCV correction accuracy.

\subsubsection{Metrics and Aggregation}
Let $E_{ik}\in\{0,1\}$ indicate whether measurement $k$ is incorrect on target
instance $i$. Within each model--dataset--relation configuration, error
redundancy is the mean pairwise Pearson correlation
\begin{equation}
\bar{\rho}_{B}
=
\frac{2}{B(B-1)}
\sum_{1\leq j<k\leq B}
\operatorname{Corr}(E_{\cdot j},E_{\cdot k}).
\label{eq:prelim_pair_corr}
\end{equation}
We summarize the corresponding loss of independent information with the
exchangeable-correlation approximation, capped at the physical budget:
\begin{equation}
B_{\mathrm{eff}}
=
\min\!\left\{
B,\,
\frac{B}{1+(B-1)\bar{\rho}_{B}}
\right\}.
\label{eq:prelim_neff}
\end{equation}
The cap is active only when a negative mean correlation would otherwise yield
$B_{\mathrm{eff}}>B$.

To measure useful evidence after the target fails, we use the
correct-measurement survival rate
\begin{equation}
S_B
=
\mathbb{E}\!\left[
\frac{1}{B-1}
\sum_{k=2}^{B}(1-E_{ik})
\;\middle|\;
E_{i1}=1
\right].
\label{eq:prelim_survival}
\end{equation}
Thus, the preferred region has lower $\bar{\rho}_{B}$ and higher $S_B$.
All reported medians and ranges are computed over the 24 configurations.
Each thin path in Fig.~\ref{fig:preliminary_failure_geometry} represents one
configuration under one protocol; each thick path is the pointwise median over
the six configurations associated with a dataset (three models and two
relation families).

\subsubsection{Full Numerical Summary}
For repeated targets at $B=(3,5,7,9)$, median error correlations are
$(0.675,0.678,0.684,0.682)$, median survival rates are
$(0.221,0.225,0.223,0.222)$, and median effective counts are
$(1.276,1.347,1.372,1.394)$. At $B=9$, the 24 repeated-target configurations
span $[0.544,0.767]$ in correlation and $[0.140,0.336]$ in survival. The
small within-path changes show that increasing the call budget mostly revisits
the same failure geometry.

Fixed probes occupy a distinct region. At $B=9$, their median correlation,
survival, and effective count are $0.046$, $0.671$, and $6.561$; their
configuration ranges are $[0.003,0.098]$ in correlation and
$[0.546,0.828]$ in survival. At every tested budget, the largest fixed-probe
correlation remains below the smallest repeated-target correlation, and the
smallest fixed-probe survival remains above the largest repeated-target
survival. The smallest margins across budgets are $0.337$ in correlation and
$0.189$ in survival. At $B=9$, all 24 paired configurations improve on both
axes; the smallest correlation reduction is $0.506$, and the smallest survival
increase is $0.360$. The ordering also holds after stratifying by dataset or
model.

Across budgets, fixed-probe median correlation decreases from $0.076$ at
$B=3$ to $0.046$ at $B=9$, while median survival changes modestly from $0.691$
to $0.671$. This is an aggregate tendency rather than a universal monotonic
trend: endpoint correlation decreases in 17 of 24 configurations and increases
in seven, while endpoint survival increases in 12 and decreases in 12. The
spread confirms that related probes expose surviving evidence but differ in
reliability, motivating covariance-aware selection rather than treating all
probes as interchangeable.

\subsection{Extended Experimental Setup}
\label{app:extended_experimental_setup}

\subsubsection{Benchmark Construction and Evaluation Splits}
\label{app:benchmark_splits}

\paragraph{Common evaluation protocol.}
{Table~\ref{tab:main_accuracy} identifies the shared samples in the
three-task comparison. We pair QCV and target-only predictions by
question for Qwen2.5-VL-7B. The following sampling protocol applies to
the separate four-task comparisons in Table~\ref{tab:main_efficiency}
and Appendix~\ref{app:additional_results}.}
For CLEVR, GQA, and AGQA-Decomp, we sample a fixed set of at most
$5{,}000$ compiler-covered targets from the official evaluation split,
stratified by relation family, answer type, and reasoning depth. If the
complete covered split contains fewer than $5{,}000$ examples, all
covered examples are retained. For ChartQA, we retain all covered
questions from the official test partitions and report the
human-authored and augmented partitions separately. The selected IDs,
compiler version, grammar, answer alphabets, and canonical answer
strings are frozen before any VLM is evaluated and will be released
with the code.

We distinguish \emph{benchmark construction} from \emph{test-time
access}. Structured annotations may be used offline to verify that a
question family admits the claimed constraints and to audit the
released benchmark slice. During actual inference, neither the
compiler nor the VLM can access the functional program, scene graph,
chart table, event timestamps, question graph, target answer, or
auxiliary answers. Moreover, the evaluation slice is selected without
using model predictions, confidence scores, or model-specific
calibration statistics.

\paragraph{CLEVR.}
We use the official validation split and retain set/count,
count--complement, existence--count, and spatial-inverse families.
The answer spaces consist of benchmark-defined categorical, Boolean,
and numerical alphabets. We report overall exact-match accuracy and
per-family accuracy. CLEVR is treated primarily as a controlled
mechanism benchmark for analyzing target-class separation, covariance
geometry, and exact versus greedy question-set selection.

\paragraph{GQA Balanced.}
We use raw images and questions from the balanced validation split and
retain examples that uniquely match the frozen existence--count or
spatial-inverse grammar. The primary metric is standard exact-match
accuracy. We additionally report the official validity and plausibility
metrics. GQA consistency is reported in a separate all-question audit,
because the standard consistency metric requires predictions for the
benchmark's complete entailed-question families rather than only the
target questions processed in the primary QCV experiment.

\paragraph{ChartQA.}
We evaluate value retrieval, signed difference, sum recomposition, and
comparison families. Numerical ranges and decimal precision are fixed
from the benchmark specification and training split before test
evaluation; the answer alphabet is never adapted to individual test
charts. Following the official protocol, a numerical answer is correct
when it lies within $5\%$ of the gold value, while non-numerical answers
require exact match. Results are reported separately on the
human-authored and augmented test sets and as their macro average.
The compiler and scorer receive only the rendered chart and target
question, never the underlying table.

\paragraph{AGQA-Decomp.}
We use the official decomposed evaluation split and retain
temporal-inverse, event-existence, and event-count--existence families.
All compared methods receive the same uniformly sampled video frames.
We report overall, binary, and open-answer accuracy, together with the
official compositional accuracy, right-for-the-wrong-reasons rate, and
internal-consistency score. The question decomposition graph is used
only to construct and audit the benchmark and for the designated
graph-supervised baselines; it is unavailable to QCV at test time.

\paragraph{MathVista-Struct.}
As an external-validity experiment, we define MathVista-Struct by
selecting table, chart, and geometry questions that can be mapped to a
finite answer alphabet and an executable arithmetic constraint. Since
this is a new diagnostic subset, we release all item IDs and report the
official MathVista accuracy only on this subset. Calibration and
evaluation are performed with five-fold cross-fitting over testmini,
with folds grouped by source dataset and image. These numbers are not
presented as MathVista leaderboard results and are never directly
compared with published full-test scores.

\paragraph{Calibration data.}
For each backbone, we use $5{,}000$ disjoint training examples for
CLEVR, GQA, and ChartQA and $2{,}000$ disjoint training videos for
AGQA-Decomp. Calibration and evaluation sets are disjoint at the
visual-input level, so two questions associated with the same image,
chart, or video cannot appear on opposite sides of the split. The
calibration set is used only to fit role-wise temperatures and
role-signature residual covariances. No test example contributes to
temperature fitting, covariance estimation, baseline prompt selection,
or stopping thresholds.

\subsubsection{Metrics}
\label{app:metrics}

Let $\tilde{y}_{0,i}$ denote the calibrated target-only prediction,
$\hat{y}_{0,i}$ the final method prediction, and $y_{0,i}$ the gold
target answer for example $i$. Overall accuracy is
\begin{equation}
\mathrm{Acc}_{\mathrm{all}}
=
\frac{1}{N}
\sum_{i=1}^{N}
\mathbf{1}[\hat{y}_{0,i}=y_{0,i}],
\end{equation}
where QCV uses its predefined target-only prediction on uncovered
examples. For query budget $B$, coverage and covered accuracy are
\begin{equation}
\begin{aligned}
\mathrm{Cov}_{B}
&=
\frac{|\mathcal{U}_{\mathrm{QCV}}|}{N},
\\
\mathrm{Acc}_{\mathrm{cov}}
&=
\frac{1}{|\mathcal{U}_{\mathrm{QCV}}|}
\sum_{i\in\mathcal{U}_{\mathrm{QCV}}}
\mathbf{1}[\hat{y}_{0,i}=y_{0,i}].
\end{aligned}
\end{equation}

The correction and corruption rates are
\begin{align}
\mathrm{CorrectionRate}
&=
\Pr\!\left(
\hat{y}_{0}=y_{0}
\mid
\tilde{y}_{0}\neq y_{0}
\right),\\
\mathrm{CorruptionRate}
&=
\Pr\!\left(
\hat{y}_{0}\neq y_{0}
\mid
\tilde{y}_{0}=y_{0}
\right).
\end{align}

For a set of $B$ measurements with error indicators $E_{ik}$, the
failure-geometry statistics are
\begin{align}
\bar{\rho}_{B}
&=
\frac{2}{B(B-1)}
\sum_{1\leq j<k\leq B}
\operatorname{Corr}(E_{\cdot j},E_{\cdot k}),\\
B_{\mathrm{eff}}
&=
\min\!\left\{
B,\,
\frac{B}{1+(B-1)\bar{\rho}_{B}}
\right\},\\
S_B
&=
\mathbb{E}\!\left[
\frac{1}{B-1}
\sum_{k=2}^{B}(1-E_{ik})
\,\middle|\,
E_{i1}=1
\right].
\end{align}
Correlations are computed within each
backbone--dataset--relation-family configuration before macro
averaging. A correlation is marked undefined rather than set to zero
when either error indicator has zero variance.

For error detection, the target margin and constraint-projection gap
are evaluated using AUROC, with model error as the positive class.

For efficiency, we report the number of visual encodings, question
evaluations, scored answer tokens, generated output tokens, input
tokens, total forward FLOPs, peak GPU memory, median latency, and
95th-percentile latency. Accuracy--FLOPs and accuracy--calls curves are
summarized by trapezoidal area under the corresponding curve.

\subsubsection{Baseline Instantiations}
\label{app:baseline_details}

\paragraph{Target and repeat baselines.}
\textsc{Target-Only} uses the same calibrated complete-alphabet
distribution as QCV and returns
$\arg\max_y p_0[y]$.
\textsc{Repeat-Greedy} queries deterministic paraphrases of the target
question without changing the measured fact and aggregates their
normalized answers by majority vote.
\textsc{Self-Consistency} generates $B$ independent target-question
reasoning trajectories and selects the most frequent normalized final
answer~\cite{wang2023selfconsistency}. Sampling temperature is selected
from $\{0.7,1.0\}$ on the calibration set and then frozen; $1.0$ is the
default setting. Ties are broken by the summed length-normalized answer
log-probability and then by canonical answer order.

\paragraph{Best-of-$N$ and search.}
We implement Best-of-$N$, Beam Search, and MCTS following the common
multimodal inference-time scaling protocol of
Lin et al.~\cite{lin2025multimodalthoughtscaling}. The nominal
reproduction uses temperature $1.0$, $N=5$ candidates for
Self-Consistency and Best-of-$N$, beam width and expansion size $4$,
and MCTS with maximum expansion $4$, $30$ iterations, and UCB
exploration constant $1.4$. The nominal consistency-enhanced verifier
aggregates five independent binary judgments. These nominal
configurations are reported separately because they may require much
more computation than QCV. In the strict table, candidate count,
verifier repetitions, beam expansion, or MCTS iterations are reduced
to the largest configuration satisfying the per-example call or FLOP
budget. Every candidate-generation and verifier forward pass is
charged to the method.

\paragraph{Question decomposition.}
\textsc{Least-to-Most} uses one call to generate a decomposition, at
most $B-2$ calls to answer subquestions, and one final synthesis call,
for a total of at most $B$ calls~\cite{zhou2023leasttomost}.
\textsc{VQD-Prompt} reproduces the prompt-only visual question
decomposition procedure of
Zhang et al.~\cite{zhang2024visualquestiondecomposition}, using the
authors' prompt format and examples drawn only from the calibration
split. Both baselines generate solution-oriented subquestions; they
are not given QCV's compiled constraints or feasible codebook.
The trained selective-decomposition model \textsc{DecoVQA+} is placed
in the extra-supervision table.

\paragraph{Logical consistency.}
The \textsc{Implication-Only} baseline receives the same valid auxiliary-question
pool as QCV but uses only pairwise equality, inverse, or implication
relations inspired by
Tascon-Morales et al.~\cite{tasconmorales2023logicalimplications}.
It does not optimize target-class separation, estimate cross-question
covariance, or perform a joint Mahalanobis projection. The original
training-time consistency-loss method is reported separately when its
required training annotations and architecture are available.

\paragraph{Recent trained-verifier and video systems.}
MM-Verify is reproduced on MathVista-Struct with its released
MM-Reasoner and MM-Verifier checkpoints
~\cite{sun2025mmverify}. Its nominal configuration uses $4$, $8$, and
$12$ rollouts, a maximum generation length of $4096$, top-$k=5$,
temperature $0.3$, and repetition penalty $1.05$; the $12$-rollout
configuration is the reported nominal system result.
Perceval is evaluated using the released perception-centric process
reward model and its truncate--regenerate and
reflect--regenerate inference procedures~\cite{min2026perceval}.
VA$^{3}$ is evaluated only on AGQA-Decomp using the authors'
question-graph supervision and video-alignment modules
~\cite{liao2024alignaggregate}. Because these systems introduce
trained reward models, additional policy training, or benchmark
question graphs, they are not treated as backbone-matched frozen-policy
baselines.

\paragraph{QCV controls and ablations.}
\textsc{Fixed-Probes} uses a predetermined relation-specific probe
order and QCV decoding but no question selection.
\textsc{Random-QCV} uniformly samples a valid auxiliary set and applies
the full decoder.
\textsc{Reliability-QCV} selects the roles with the highest marginal
calibration accuracy.
\textsc{Diagonal-QCV} removes all cross-question covariance blocks.
\textsc{Identity-QCV} replaces the calibrated metric with the identity
matrix.
\textsc{No-Code} independently selects each question's highest
probability answer and aggregates only target-compatible surface
answers, without feasible-code projection.
\textsc{Exact-QCV} enumerates all
$\binom{M}{B-1}$ subsets whenever this quantity is at most $10^4$;
otherwise the deterministic greedy output is retained. These controls
share identical answer distributions, calibration examples, and
candidate pools with full QCV.

\subsubsection{Resource Matching}
\label{app:resource_matching}

\paragraph{Call-matched evaluation.}
On a covered example, QCV performs one target evaluation and exactly
$B-1$ auxiliary-question evaluations. Self-Consistency performs
exactly $B$ target rollouts. A decomposition or verifier method is
admitted to the call-matched table only when all policy, decomposition,
synthesis, and verifier calls together do not exceed $B$. Batched
evaluation of several candidates is not treated as free: its token
count and FLOPs are measured using the complete batch.

\paragraph{Compute-matched evaluation.}
Call count alone is insufficient because QCV scores complete finite
answer alphabets, whereas a generative baseline may produce long
reasoning chains or use an external verifier. For QCV, the exact number
of scored answer tokens is
\begin{equation}
T_{\mathrm{score}}
=
\sum_{q_k\in\bar{\mathcal{Q}}}
\sum_{a\in\mathcal{Y}_{\tau_k}}
L(a).
\end{equation}
For generative methods, every sampled reasoning token, final-answer
token, verifier-input token, and verifier-output token is included.
The strict compute-matched configuration for baseline $b$ must satisfy
\begin{equation}
\mathrm{FLOPs}_{b}(u)
\leq
\mathrm{FLOPs}_{\mathrm{QCV}}(u)
\end{equation}
for the same example $u$. We report both nominal and compute-matched
versions when the published setting exceeds this bound.

Every method uses one visual encoding per example whenever supported
by the architecture. The visual representation is cached across
questions, samples, or verifier passes; unsupported cache reuse is
reported explicitly and its cost remains included. CPU-side question
compilation and codebook enumeration are included in end-to-end
latency, although they do not contribute to VLM forward FLOPs.
External-verifier parameter counts, visual encodings, and FLOPs are
reported separately.

\subsubsection{Backbones and Inference Details}
\label{app:implementation_details}

\paragraph{Policy models.}
We use the official checkpoints and processors:
Qwen2.5-VL-7B-Instruct, LLaVA-OneVision-Qwen2-7B-OV, and
InternVL3-8B. All three are evaluated on the main benchmark suite.
Images are processed at each backbone's official resolution. For
AGQA-Decomp, we uniformly sample $32$ frames and use the same frame
indices for all methods operating on the same backbone--video pair.

All models are evaluated in bfloat16 without weight quantization,
LoRA, test-time fine-tuning, or gradient updates. The target-only and
QCV prompts request a canonical short answer. Generative direct and
subquestion calls use a maximum of $32$ new tokens; reasoning
trajectories terminate at the first parseable final answer, model EOS,
or a hard cap of $512$ new tokens. All tokens generated before
termination are included in the resource accounting.

\paragraph{Answer scoring and calibration.}
Each answer candidate is tokenized without the prompt prefix. Padding,
special tokens, and the end-of-answer token are excluded from answer
length. Candidates belonging to the same question are teacher-forced
in one padded batch using a shared prompt prefix and cached visual
representation. Their score is the mean token log-probability.
For each canonical role $\tau$, a positive scalar temperature
$T_\tau$ is fitted by minimizing categorical negative log-likelihood
on the calibration set. The optimizer is run to numerical convergence,
and the fitted temperature is frozen before evaluation.

Answer alphabets, canonical strings, numerical ranges, numerical
precision, subtraction closure, and tie order are all fixed before
test evaluation. No test answer is added to an alphabet after model
scoring. The same answer normalizer is applied to every method.
Unparseable generated answers are counted as errors rather than
silently remapped to a frequent label.

\paragraph{Covariance and selection.}
Residuals are stacked only across calibration samples sharing an
identical ordered role signature and identical canonical alphabets.
The covariance is estimated using identity-target Ledoit--Wolf
shrinkage and
\begin{equation}
\alpha_{\rho}
=
\max\{\alpha_{\mathrm{LW}},1/N_{\rho}\}.
\end{equation}
A signature is unsupported when $N_\rho<2$, its residual variance is
zero, or the resulting covariance is not positive definite. Matrix
eigendecomposition, inverse square roots, target-class distances, and
decoder energies are computed in float64. QCV executes exactly
$B-1$ greedy steps and resolves exact ties by compiler template index.
There is no learned question selector, early-stopping threshold,
accuracy weight, covariance weight, or dataset-specific selection
coefficient.

\paragraph{Hardware and profiling.}
All strict experiments are executed with one NVIDIA A100 40GB GPU per
worker, batch size one at the visual-input level, PyTorch, and the
official Hugging Face or author-released implementations. Different
workers process disjoint examples but do not shard a model across
GPUs. Latency is measured after $20$ warm-up examples with CUDA
synchronization and includes preprocessing, visual encoding, question
scoring, decoding, and CPU-side QCV operations. We report median and
95th-percentile latency over at least $500$ examples. Peak memory is
the maximum allocated GPU memory, and forward FLOPs are measured using
the actual image, frame, prompt, candidate, and generated-token
lengths.

\subsubsection{Randomness and Statistical Testing}
\label{app:statistics}

QCV, target-only decoding, and deterministic ablations are run once
because their inference paths and tie rules are fixed. Sampling,
random-probe, Best-of-$N$, Beam Search, and MCTS baselines are run with
three random seeds. Their tables report the mean and standard
deviation across seeds.

{For the three-task accuracy difference in Q1, we resample
images with replacement, retaining each image's questions and paired
predictions within each dataset or ChartQA split. We compute the macro
average in each of 10,000 replicates and take the 2.5th and 97.5th
percentiles as the confidence limits. The four-task comparisons use
10,000 paired bootstrap replicates at the question level.}
Differences in paired binary correctness are additionally tested using
McNemar's test. Holm--Bonferroni correction is applied to the
pre-registered primary comparisons across backbones and datasets.

\section{Additional Experimental Results}
\label{app:additional_results}

\subsection{Detailed Failure-Geometry Budget Audit}
\label{app:mech_failure_geometry}

This diagnostic audit is separate from the main-table evaluation
slice. It crosses Qwen2.5-VL-3B, Qwen2.5-VL-7B, and
LLaVA-OneVision-7B with CLEVR, GQA, ChartQA, and AGQA-Decomp and two
relation families, giving 24 configurations. For every configuration,
method, and budget $B\in\{3,5,7,9\}$, we aggregate 320 covered targets.
The five methods are Fixed-Probes, Random-QCV, Reliability-QCV,
Diagonal-QCV, and full QCV. This yields 480
configuration--method--budget cells and 153,600 method-level target
evaluations. Accordingly, the audit aggregates and sampling frame
differ from Table~\ref{tab:main_correction}, and their numerical
summaries should not be equated.

Within each cell, $\bar\rho_B$, $B_{\mathrm{eff}}$, and $S_B$ follow
Eqs.~\eqref{eq:prelim_pair_corr}, \eqref{eq:prelim_neff},
and~\eqref{eq:prelim_survival}, respectively. Correction rate is
\begin{equation}
\Pr(\hat y_0=y_0\mid \widetilde y_0\neq y_0),
\label{eq:m1_correction_rate}
\end{equation}
where $\widetilde y_0$ is the calibrated target-only prediction and
$\hat y_0$ is the decoded prediction. Figure medians are computed
over the six backbone--family configurations within each dataset;
the text reports medians over all 24 configurations. Spearman
coefficients are computed over all 480 cell summaries. The faint
top-axis guides use $B=5$ only to visualize equal
$B_{\mathrm{eff}}$ references, whereas each plotted bubble uses the
$B_{\mathrm{eff}}$ computed from its own physical budget.

At $B=3$, the QCV medians are $\bar\rho_B=0.063$,
$S_B=0.703$, $B_{\mathrm{eff}}=2.66$, and 22.8\% correction; at
$B=9$, they are 0.031, 0.741, 7.23, and 32.5\%, respectively.
Error correlation decreases, effective count increases, and
correction improves at every budget step in all 24 QCV paths.
Survival improves from the first to the last budget in all 24 paths,
although only 18 are monotone at every intermediate step. At $B=9$,
the method-level medians are:
\begin{table}[!htbp]
\centering
\scriptsize
\setlength{\tabcolsep}{3.6pt}
\renewcommand{\arraystretch}{1.04}
\begin{tabular}{lrrrr}
\toprule
\rowcolor{TableHeaderGray}
Method & $\bar\rho_B$ & $S_B$ & $B_{\mathrm{eff}}$ & Corr. \\
\midrule
Fixed-Probes    & 0.046 & 0.671 & 6.57 & 22.4 \\
Random-QCV      & 0.058 & 0.685 & 6.15 & 25.7 \\
Reliability-QCV & 0.085 & 0.725 & 5.36 & 26.9 \\
Diagonal-QCV    & 0.043 & 0.720 & 6.70 & 30.1 \\
\rowcolor{TableOursGray}
\textbf{QCV}    & \textbf{0.031} & \textbf{0.741}
                & \textbf{7.23} & \textbf{32.5} \\
\bottomrule
\end{tabular}
\caption{Failure-geometry audit at $B=9$. Correction is a percentage;
all other entries use their natural units.}
\label{tab:m1_failure_geometry_b9}
\end{table}

Reliability-QCV preserves relatively strong evidence but retains
more correlated errors, while fixed probes decorrelate errors more
than Random-QCV but preserve less correct evidence and correct fewer
initial mistakes. This separation of the controls indicates that
neither reliability nor decorrelation alone explains the observed
correction ordering. At $B=9$, the full method ordering by median
correction rate is identical within each of the four datasets.
Across all cells, correction is negatively associated with
$\bar\rho_B$ ($r_s=-0.673$) and positively associated with $S_B$
($r_s=0.765$) and $B_{\mathrm{eff}}$ ($r_s=0.612$); these are
descriptive associations rather than causal estimates.

\subsection{Detailed Target-Separation Audit}
\label{app:mech_target_separation}

We test how strongly the geometry used by QCV is associated with
correction success. For each diagnostic example at $B=5$, we record the
target-class
separation $d_{\mathrm{tar}}$, whitened residual radius
$r=\lVert W\epsilon\rVert_2$, and normalized coefficient
\begin{equation}
\kappa=\frac{2\lVert W\epsilon\rVert_2}{d_{\mathrm{tar}}}.
\label{eq:empirical_kappa}
\end{equation}
This audit is separate from the main-table evaluation slice. It
contains 9,600 examples from Qwen2.5-VL-3B, Qwen2.5-VL-7B, and
LLaVA-OneVision-7B, balanced across CLEVR, GQA, ChartQA, and
AGQA-Decomp with 800 examples per backbone--dataset pair and 400 per
mechanism family within each pair. We distinguish corrected,
retained-error, corrupted, and unchanged-correct outcomes using the
target-only and final predictions. The exported quantities are used
as an empirical diagnostic; the audit does not independently certify
every premise of the sufficient condition in
Equation~\ref{eq:main_correction_condition}.

\begin{figure}[!htbp]
\centering
\includegraphics[width=\columnwidth]
{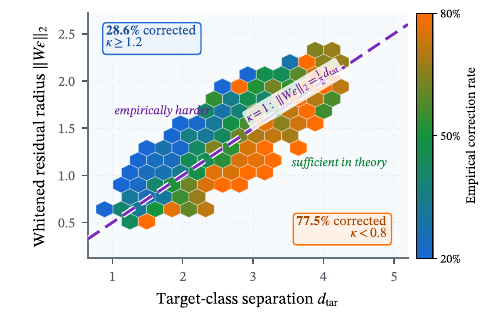}
\caption{\textbf{Theoretical boundary meets empirical correction.}
The dashed line is the deterministic sufficient boundary
$\lVert W\epsilon\rVert_2=d_{\mathrm{tar}}/2$ under the theorem's
premises; hexagons show empirical correction among initially wrong
cases in the separate diagnostic audit. Correction decreases from
$77.5\%$ for $\kappa<0.8$ to $28.6\%$ for $\kappa\geq1.2$.}
\label{fig:appendix_theory_empirical_geometry}
\end{figure}

Figure~\ref{fig:appendix_theory_empirical_geometry} provides a compact
overlay of the deterministic sufficient boundary and empirical correction,
while Figure~\ref{fig:m2_target_separation} gives the complete
outcome-specific phase portraits. Both reveal a clear monotonic
degradation as $\kappa$ increases through the normalized reference
boundary. Overall final accuracy on this audit is 81.4\%; it is not
directly comparable to the main-table covered accuracy.
Final correctness is 94.0\% for $\kappa<0.8$ and 57.0\% for
$\kappa\geq1.2$. Among initially incorrect examples, correction falls
monotonically from 77.5\% for $\kappa<0.8$ to 64.8\% for
$0.8\leq\kappa<1$, 51.0\% for $1\leq\kappa<1.2$, and 28.6\% for
$\kappa\geq1.2$. Aggregating at the reference boundary gives the same
pattern: final correctness is 90.3\% below $\kappa=1$ versus 71.1\%
above it, while correction is 67.9\% versus 42.3\%.

The contours localize the failure modes. Median $\kappa$ is 0.995 for
corrected examples versus 1.126 for retained errors, and 0.948 for
unchanged-correct examples versus 1.052 for corruptions. Moreover,
80.6\% of retained errors and 64.0\% of corruptions have
$\kappa>0.95$. Corruption is rare---178 of 9,600 examples, or 2.9\%
of initially correct predictions---and concentrates near or above the
reference boundary. Separation also matters beyond the ratio: within
$\kappa<1$, correction is 57.4\% (39/68) when
$d_{\mathrm{tar}}<1.5$ and 75.8\% (400/528) when
$d_{\mathrm{tar}}>3$. These associations are consistent with
selecting auxiliary questions that increase target-class separation
before joint decoding.

\subsection{Budget Scaling and Resource Accounting}
\label{app:budget_resources}

\begin{figure*}[t]
\centering
\begin{minipage}[t]{0.485\textwidth}
\centering
\begin{tikzpicture}
\begin{axis}[
    width=\linewidth,
    height=4.35cm,
    xlabel={Question / search evaluations},
    ylabel={Macro accuracy (\%)},
    xmin=2.6, xmax=9.4,
    ymin=73.5, ymax=79.5,
    xtick={3,5,7,9},
    ytick={74,75,76,77,78,79},
    grid=major,
    grid style={draw=black!10, line width=0.3pt},
    axis line style={black!55},
    tick style={black!55},
    legend style={
      font=\scriptsize,
      at={(0.5,1.02)},
      anchor=south,
      legend columns=3,
      draw=none,
      fill=none,
      column sep=5pt
    },
    tick label style={font=\scriptsize},
    label style={font=\small}
]
\addplot+[color=BudgetGray, mark=o, mark options={fill=white},
  line width=1.05pt] coordinates
  {(3,74.4) (5,74.8) (7,75.1) (9,75.2)};
\addlegendentry{Self-Consistency}
\addplot+[color=BudgetTeal, mark=square*, line width=1.15pt] coordinates
  {(3,75.0) (5,75.8) (7,76.1) (9,76.2)};
\addlegendentry{MCTS}
\addplot+[color=BudgetOrange, mark=triangle*, line width=1.5pt] coordinates
  {(3,77.4) (5,78.4) (7,78.9) (9,79.0)};
\addlegendentry{\textbf{QCV}}
\end{axis}
\end{tikzpicture}
\end{minipage}
\hfill
\begin{minipage}[t]{0.485\textwidth}
\centering
\begin{tikzpicture}
\begin{axis}[
    width=\linewidth,
    height=4.35cm,
    xlabel={Forward FLOPs ($10^{12}$)},
    ylabel={Macro accuracy (\%)},
    xmin=14.0, xmax=27.2,
    ymin=73.5, ymax=79.5,
    xtick={15,19,23,27},
    ytick={74,75,76,77,78,79},
    grid=major,
    grid style={draw=black!10, line width=0.3pt},
    axis line style={black!55},
    tick style={black!55},
    legend style={
      font=\scriptsize,
      at={(0.5,1.02)},
      anchor=south,
      legend columns=3,
      draw=none,
      fill=none,
      column sep=5pt
    },
    tick label style={font=\scriptsize},
    label style={font=\small}
]
\addplot+[color=BudgetGray, mark=o, mark options={fill=white},
  line width=1.05pt] coordinates
  {(14.7,74.4) (18.6,74.8) (22.5,75.1) (26.3,75.2)};
\addlegendentry{Self-Consistency}
\addplot+[color=BudgetTeal, mark=square*, line width=1.15pt] coordinates
  {(14.9,75.0) (18.8,75.8) (22.7,76.1) (26.4,76.2)};
\addlegendentry{MCTS}
\addplot+[color=BudgetOrange, mark=triangle*, line width=1.5pt] coordinates
  {(15.0,77.4) (18.9,78.4) (22.8,78.9) (26.6,79.0)};
\addlegendentry{\textbf{QCV}}
\end{axis}
\end{tikzpicture}
\end{minipage}
\caption{\textbf{Accuracy versus test-time budget.}
QCV retains a clear advantage under both call-based (left) and measured
FLOP-based (right) accounting. Each baseline uses the largest
configuration that does not exceed QCV's per-example FLOP budget.}
\label{fig:qcv_budget_curves}
\end{figure*}
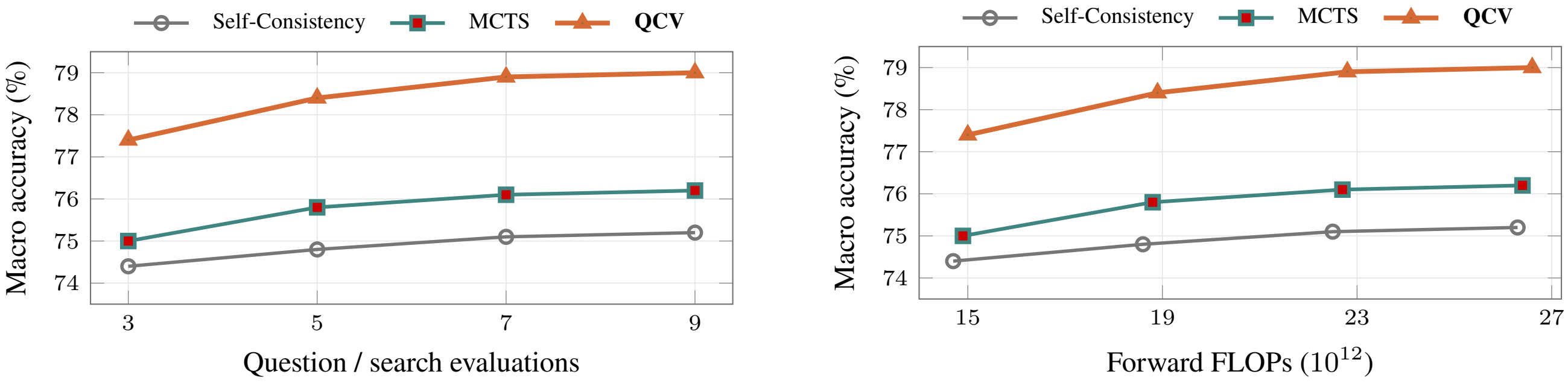

Table~\ref{tab:qcv_budget_scaling} gives the complete QCV results behind
Figure~\ref{fig:qcv_budget_curves}. Accuracy rises rapidly through $B=5$
and then saturates. Coverage decreases because larger budgets require
valid questions and calibrated covariance estimates for more role
signatures; target-only fallback is included in overall accuracy.

\begin{table*}[t]
\centering
\scriptsize
\renewcommand{\arraystretch}{1.06}
\setlength{\tabcolsep}{3.7pt}
\resizebox{\textwidth}{!}{%
\begin{tabular}{c|ccccc|cccc|cc}
\toprule
\rowcolor{TableHeaderGray}
$B$ & CLEVR & GQA & ChartQA & AGQA-D & Avg.
& Cov. & $\mathrm{Acc}_{\mathrm{cov}}$ & Corr. & Corrupt.
& Calls & FLOPs \\
\midrule
3 & 92.7 & 71.8 & 86.9 & 58.3 & 77.4
& 94.8 & 78.1 & 21.9 & 2.8 & 3 & 15.0 \\
\rowcolor{TableOursGray}
5 & \textbf{93.5} & \textbf{72.7} & \textbf{87.6} & \textbf{59.7}
& \textbf{78.4} & 89.7 & 80.3 & 27.3 & 3.6 & 5 & 18.9 \\
7 & 94.0 & 73.3 & 88.0 & 60.3 & 78.9
& 84.1 & 81.6 & 29.5 & 4.0 & 7 & 22.8 \\
9 & 94.2 & 73.5 & 88.1 & 60.2 & 79.0
& 78.6 & 82.8 & 30.2 & 4.3 & 9 & 26.6 \\
\bottomrule
\end{tabular}}
\caption{QCV budget scaling with Qwen2.5-VL-7B. All rates and
accuracies are percentages; FLOPs are per example in $10^{12}$.}
\label{tab:qcv_budget_scaling}
\end{table*}

Table~\ref{tab:qcv_resources} separates call-matched,
compute-matched, and nominal configurations. Call matching alone
understates the cost of sampled trajectories and search. QCV requires
nearly the same forward FLOPs as the compute-matched baselines and is
2.6 points more accurate than the strongest such search baseline.
Nominal Beam Search and MCTS obtain modest additional accuracy at
substantially greater computation and latency.

\begin{table*}[t]
\centering
\scriptsize
\renewcommand{\arraystretch}{1.03}
\setlength{\tabcolsep}{3.0pt}
\resizebox{\textwidth}{!}{%
\begin{tabular}{llrrrrrrrrr}
\toprule
\rowcolor{TableHeaderGray}
Method & Regime & Calls & Scored & Generated & Text input
& FLOPs & Memory & Median & P95 & Acc. \\
\midrule
Target-only & single
& 1 & 52 & 0 & 74 & 11.2 & 18.1 & 0.46 & 0.61 & 73.9 \\
Repeated target & strict
& 5 & 260 & 0 & 370 & 18.3 & 18.6 & 0.98 & 1.31 & 74.2 \\
\midrule
\multirow{3}{*}{Self-Consistency}
& call-matched & 5 & 0 & 684 & 370 & 28.7 & 18.9 & 2.38 & 3.11 & 74.9 \\
& compute-matched & 5 & 0 & 192 & 370 & 18.6 & 18.7 & 1.54 & 2.06 & 74.8 \\
& nominal & 5 & 0 & 1046 & 370 & 36.4 & 19.4 & 3.62 & 4.74 & 75.1 \\
\midrule
\multirow{3}{*}{Best-of-$N$}
& call-matched & 5 & 0 & 546 & 331 & 26.9 & 19.2 & 2.47 & 3.22 & 75.5 \\
& compute-matched & 5 & 0 & 164 & 331 & 18.7 & 19.0 & 1.67 & 2.21 & 75.4 \\
& nominal & 10 & 0 & 1078 & 728 & 43.8 & 20.4 & 4.98 & 6.41 & 76.1 \\
\midrule
\multirow{3}{*}{Beam Search}
& call-matched & 5 & 0 & 498 & 354 & 25.8 & 19.8 & 2.31 & 3.02 & 75.7 \\
& compute-matched & 5 & 0 & 151 & 354 & 18.5 & 19.4 & 1.63 & 2.18 & 75.6 \\
& nominal & 17 & 0 & 1326 & 1118 & 58.7 & 21.1 & 6.42 & 8.15 & 76.4 \\
\midrule
\multirow{3}{*}{MCTS}
& call-matched & 5 & 0 & 472 & 346 & 25.5 & 19.8 & 2.52 & 3.31 & 75.9 \\
& compute-matched & 5 & 0 & 143 & 346 & 18.8 & 19.5 & 1.69 & 2.27 & 75.8 \\
& nominal & 31 & 0 & 2388 & 2136 & 102.6 & 22.6 & 11.83 & 14.92 & 76.8 \\
\midrule
\rowcolor{TableOursGray}
\textbf{QCV (ours)} & strict / nominal
& 5 & 286 & 0 & 226 & 18.9 & 18.8 & 1.12 & 1.48 & \textbf{78.4} \\
\bottomrule
\end{tabular}}
\caption{Per-example resource measurements on Qwen2.5-VL-7B at
$B=5$. ``Scored'' counts teacher-forced answer tokens and
``Generated'' counts autoregressive output tokens. FLOPs are in
$10^{12}$, memory in GiB, and latency in seconds on one A100 40GB.}
\label{tab:qcv_resources}
\end{table*}

\subsection{Complete Component Analysis}
\label{app:complete_ablation}

Table~\ref{tab:qcv_complete_ablation} isolates the feasible code,
metric, and selection rule. No-Code suffers the largest loss, while
Identity-QCV and Diagonal-QCV recover part of the gain. Full residual
whitening performs best among practical variants. Exact-QCV improves
over greedy QCV by only 0.2 points.

\begin{table*}[t]
\centering
\scriptsize
\renewcommand{\arraystretch}{1.04}
\setlength{\tabcolsep}{3.8pt}
\resizebox{\textwidth}{!}{%
\begin{tabular}{lccccc|ccc}
\toprule
\rowcolor{TableHeaderGray}
Variant & CLEVR & GQA & ChartQA & AGQA-D & Avg.
& Cov. & Corr. & Corrupt. \\
\midrule
Target-only
& 88.8 & 68.0 & 83.7 & 54.9 & 73.9 & 100.0 & -- & -- \\
No-Code
& 90.8 & 69.7 & 85.4 & 57.0 & 75.7 & 89.7 & 17.9 & 3.8 \\
Identity-QCV
& 91.9 & 70.8 & 86.4 & 58.1 & 76.8 & 89.7 & 22.4 & 4.0 \\
Fixed related probes
& 91.3 & 70.6 & 86.3 & 58.1 & 76.6 & 91.8 & 21.8 & 4.1 \\
Random-QCV
& 91.1 & 70.4 & 86.1 & 58.7 & 76.6 & 92.2 & 21.2 & 3.9 \\
Reliability-QCV
& 91.6 & 70.9 & 86.5 & 58.9 & 77.0 & 91.3 & 23.0 & 3.8 \\
Diagonal-QCV
& 92.4 & 71.8 & 87.0 & 58.8 & 77.5 & 89.7 & 24.4 & 3.8 \\
\rowcolor{TableOursGray}
\textbf{QCV (greedy)}
& \textbf{93.5} & \textbf{72.7} & \textbf{87.6} & \textbf{59.7}
& \textbf{78.4} & 89.7 & 27.3 & 3.6 \\
Exact-QCV
& 93.7 & 72.9 & 87.8 & 59.9 & 78.6 & 89.7 & 27.9 & 3.5 \\
\bottomrule
\end{tabular}}
\caption{Complete QCV ablation on Qwen2.5-VL-7B at $B=5$.
Overall accuracy includes target-only fallback.}
\label{tab:qcv_complete_ablation}
\end{table*}

Exact enumeration applies to 83.6\% of covered examples under the
$10^4$-subset limit. Greedy and exact search select the same auxiliary
set on 91.8\% of this subset, and the median ratio
$d_{\mathrm{tar}}^{\mathrm{greedy}}/
d_{\mathrm{tar}}^{\mathrm{exact}}$ is 0.994. Exact selection increases
CPU-side selection latency by $7.6\times$ without changing the number
of VLM evaluations.

\subsection{Randomness and Paired Significance}
\label{app:additional_statistics}

{In the separate four-task evaluation,}
Table~\ref{tab:qcv_seeds} reports three-seed estimates for stochastic
methods. Their variability is small relative to QCV's margin.
Table~\ref{tab:qcv_significance} gives paired-bootstrap confidence
intervals and paired tests; every registered comparison remains
significant after Holm--Bonferroni correction.

\begin{table*}[t]
\centering
\small
\setlength{\tabcolsep}{7.0pt}
\begin{tabular}{lccccc}
\toprule
\rowcolor{TableHeaderGray}
Method & CLEVR & GQA & ChartQA & AGQA-D & Avg. \\
\midrule
Self-Consistency
& 89.6{\scriptsize$\pm$}0.08
& 68.7{\scriptsize$\pm$}0.11
& 84.5{\scriptsize$\pm$}0.09
& 56.4{\scriptsize$\pm$}0.16
& 74.8{\scriptsize$\pm$}0.07 \\
Best-of-$N$
& 90.1{\scriptsize$\pm$}0.10
& 69.3{\scriptsize$\pm$}0.15
& 85.0{\scriptsize$\pm$}0.11
& 57.2{\scriptsize$\pm$}0.18
& 75.4{\scriptsize$\pm$}0.09 \\
Beam Search
& 90.4{\scriptsize$\pm$}0.07
& 69.6{\scriptsize$\pm$}0.13
& 85.2{\scriptsize$\pm$}0.10
& 57.1{\scriptsize$\pm$}0.15
& 75.6{\scriptsize$\pm$}0.08 \\
MCTS
& 90.6{\scriptsize$\pm$}0.12
& 69.8{\scriptsize$\pm$}0.17
& 85.5{\scriptsize$\pm$}0.14
& 57.3{\scriptsize$\pm$}0.22
& 75.8{\scriptsize$\pm$}0.12 \\
Random-QCV
& 91.1{\scriptsize$\pm$}0.14
& 70.4{\scriptsize$\pm$}0.18
& 86.1{\scriptsize$\pm$}0.12
& 58.7{\scriptsize$\pm$}0.21
& 76.6{\scriptsize$\pm$}0.11 \\
\midrule
\rowcolor{TableOursGray}
\textbf{QCV (deterministic)}
& \textbf{93.5} & \textbf{72.7} & \textbf{87.6}
& \textbf{59.7} & \textbf{78.4} \\
\bottomrule
\end{tabular}
\caption{Mean $\pm$ standard deviation over three seeds on
Qwen2.5-VL-7B at $B=5$. QCV is deterministic.}
\label{tab:qcv_seeds}
\end{table*}

\begin{table*}[t]
\centering
\small
\setlength{\tabcolsep}{7.0pt}
\begin{tabular}{lcccc}
\toprule
\rowcolor{TableHeaderGray}
Comparison & $\Delta$Acc. & Bootstrap 95\% CI
& $p_{\mathrm{McN}}$ & $p_{\mathrm{Holm}}$ \\
\midrule
QCV vs. Target-only
& +4.50 & [4.16, 4.85] & $2.1\!\times\!10^{-31}$ & $1.3\!\times\!10^{-30}$ \\
QCV vs. Self-Consistency
& +3.60 & [3.25, 3.94] & $7.8\!\times\!10^{-23}$ & $3.9\!\times\!10^{-22}$ \\
QCV vs. Best-of-$N$
& +3.00 & [2.67, 3.34] & $4.6\!\times\!10^{-18}$ & $1.8\!\times\!10^{-17}$ \\
QCV vs. Beam Search
& +2.80 & [2.47, 3.14] & $2.4\!\times\!10^{-16}$ & $7.2\!\times\!10^{-16}$ \\
QCV vs. MCTS
& +2.60 & [2.27, 2.94] & $6.9\!\times\!10^{-15}$ & $1.4\!\times\!10^{-14}$ \\
QCV vs. Implication projection
& +2.50 & [2.17, 2.83] & $2.1\!\times\!10^{-14}$ & $2.1\!\times\!10^{-14}$ \\
\bottomrule
\end{tabular}
\caption{Paired inference for QCV versus strict baselines on identical
evaluation examples across the four datasets. Accuracy differences
are percentage points. Confidence intervals use 10,000 paired
bootstrap samples; $p_{\mathrm{McN}}$ is the two-sided McNemar test and
$p_{\mathrm{Holm}}$ its correction over the six comparisons.}
\label{tab:qcv_significance}
\end{table*}

\subsection{Benchmark-Specific Metrics}
\label{app:benchmark_specific_results}

{In the four-task breakdown (Table~\ref{tab:qcv_dataset_breakdown}),}
QCV improves every CLEVR relation family, with the largest gain on
spatial inverses. On GQA, consistency improves more than validity or
plausibility. The larger ChartQA gain on human-authored questions shows
that the improvement is not restricted to templated augmented
questions. On AGQA-Decomp, QCV improves answer and compositional
accuracy while reducing right-for-the-wrong-reasons cases.

\begin{table*}[t]
\centering
\fontsize{8}{9}\selectfont
\captionsetup{font=small,skip=5pt}
\renewcommand{\arraystretch}{1.00}
\setlength{\tabcolsep}{17.9pt}
\resizebox{0.985\textwidth}{!}{%
\begin{tabular}{llrrrrrr}
\toprule
\rowcolor{TableHeaderGray}
Dataset & Method & Overall & M1 & M2 & M3 & M4 & M5 \\
\midrule
\multirow{3}{*}{CLEVR}
& Target-only & 88.8 & 90.8 & 88.1 & 92.0 & 84.3 & -- \\
& Implication projection & 90.8 & 92.5 & 90.1 & 93.0 & 87.6 & -- \\
\rowcolor{TableOursGray}
& \textbf{QCV} & \textbf{93.5} & \textbf{95.1} & \textbf{93.2}
& \textbf{95.4} & \textbf{90.3} & -- \\
\midrule
\multirow{3}{*}{GQA Balanced}
& Target-only & 68.0 & 97.2 & 98.1 & 82.6 & -- & -- \\
& Implication projection & 69.9 & 97.6 & 98.4 & 85.1 & -- & -- \\
\rowcolor{TableOursGray}
& \textbf{QCV} & \textbf{72.7} & \textbf{98.4} & \textbf{98.8}
& \textbf{89.3} & -- & -- \\
\midrule
\multirow{3}{*}{ChartQA}
& Target-only & 83.7 & 77.4 & 90.0 & -- & -- & -- \\
& Implication projection & 85.7 & 80.8 & 90.6 & -- & -- & -- \\
\rowcolor{TableOursGray}
& \textbf{QCV} & \textbf{87.6} & \textbf{83.0} & \textbf{92.2}
& -- & -- & -- \\
\midrule
\multirow{3}{*}{AGQA-Decomp}
& Target-only & 54.9 & 64.2 & 45.6 & 39.7 & 18.8 & 61.3 \\
& MCTS & 57.3 & 66.7 & 47.9 & 42.1 & 16.9 & 65.8 \\
\rowcolor{TableOursGray}
& \textbf{QCV} & \textbf{59.7} & \textbf{69.5} & \textbf{49.9}
& \textbf{46.8} & \textbf{12.9} & \textbf{72.4} \\
\bottomrule
\end{tabular}%
}
\caption{Benchmark-specific results on Qwen2.5-VL-7B at $B=5$.
CLEVR M1--M4 are set/count, count--complement, existence--count, and
spatial inverse; GQA M1--M3 are validity, plausibility, and consistency;
ChartQA M1--M2 are human and augmented relaxed accuracy; AGQA-Decomp
M1--M5 are binary, open-answer, compositional accuracy, RWR (lower is
better), and internal consistency.}
\label{tab:qcv_dataset_breakdown}
\end{table*}

\subsection{MathVista-Struct and Extra Supervision}
\label{app:mathvista_extra_supervision}

Table~\ref{tab:mathvista_crossfit} reports five-fold cross-fitting on
MathVista-Struct. Each fold is calibrated on the other four folds and
evaluated only on held-out images. QCV improves target-only decoding by
6.6 points and outperforms the separately trained verifier systems on
this diagnostic subset.

\begin{table*}[t]
\centering
\fontsize{8}{9}\selectfont
\captionsetup{font=small,skip=5pt}
\renewcommand{\arraystretch}{1.00}
\setlength{\tabcolsep}{11.5pt}
\resizebox{0.985\textwidth}{!}{%
\begin{tabular}{llcccccc}
\toprule
\rowcolor{TableHeaderGray}
Method & Backbone & Fold 1 & Fold 2 & Fold 3 & Fold 4 & Fold 5 & Mean $\pm$ SD \\
\midrule
Target-only & Qwen2.5-VL-7B
& 60.7 & 61.4 & 60.1 & 61.0 & 59.8 & 60.6{\fontsize{8}{9}\selectfont$\pm$}0.6 \\
Self-Consistency & Qwen2.5-VL-7B
& 62.0 & 62.7 & 61.2 & 62.4 & 61.5 & 62.0{\fontsize{8}{9}\selectfont$\pm$}0.6 \\
Best-of-$N$ & Qwen2.5-VL-7B
& 63.1 & 63.5 & 62.4 & 63.0 & 62.7 & 62.9{\fontsize{8}{9}\selectfont$\pm$}0.4 \\
MM-Verify & MM-Reasoner-7B + MM-Verifier-7B
& 65.6 & 66.2 & 65.0 & 66.1 & 65.4 & 65.7{\fontsize{8}{9}\selectfont$\pm$}0.5 \\
Perceval & Qwen2.5-VL-7B + PRM
& 64.8 & 65.3 & 64.1 & 65.0 & 64.5 & 64.7{\fontsize{8}{9}\selectfont$\pm$}0.5 \\
\rowcolor{TableOursGray}
\textbf{QCV (ours)} & Qwen2.5-VL-7B
& \textbf{67.2} & \textbf{67.8} & \textbf{66.5}
& \textbf{67.4} & \textbf{66.9}
& \textbf{67.2{\fontsize{8}{9}\selectfont$\pm$}0.5} \\
\bottomrule
\end{tabular}%
}
\caption{Five-fold MathVista-Struct accuracy (\%). Folds are grouped by
source dataset and image. MM-Verify and Perceval use trained verifier
or reward-model supervision and are outside the strict frozen-policy
ranking.}
\label{tab:mathvista_crossfit}
\end{table*}

Table~\ref{tab:extra_supervision} separates methods that use training
beyond the frozen-backbone protocol or benchmark question graphs.
These are reruns on the compiler-supported slices rather than copied
full-benchmark leaderboard values. QCV uses only disjoint calibration
labels for temperatures and residual covariance.

\begin{table*}[t]
\centering
\scriptsize
\captionsetup{font=small,skip=5pt}
\renewcommand{\arraystretch}{1.00}
\setlength{\tabcolsep}{3.6pt}
\resizebox{0.985\textwidth}{!}{%
\begin{tabular}{lllccc}
\toprule
\rowcolor{TableHeaderGray}
Method & Backbone & Additional information / training
& GQA & MathVista-Struct & AGQA-D \\
\midrule
Training-time logical consistency
& Qwen2.5-VL-7B + LoRA
& relation-pair labels and consistency loss
& 71.4 & -- & -- \\
DecoVQA+
& InternVL-Chat-V1.5
& selective-decomposition LoRA tuning
& 70.9 & -- & -- \\
MM-Verify
& MM-Reasoner-7B + MM-Verifier-7B
& reasoner/verifier SFT and 12 rollouts
& -- & 65.7 & -- \\
Perceval
& Qwen2.5-VL-7B + PRM
& perception-centric PRM and regeneration
& -- & 64.7 & -- \\
VA$^{3}$
& author-released best VideoQA base + VA$^{3}$
& question graph, video aligner, and aggregator training
& -- & -- & 58.8 \\
\midrule
\rowcolor{TableOursGray}
\textbf{QCV (ours)}
& Qwen2.5-VL-7B
& frozen VLM; disjoint calibration only
& \textbf{72.7} & \textbf{67.2} & \textbf{59.7} \\
\bottomrule
\end{tabular}%
}
\caption{Comparison with extra-supervision methods. Dashes mark
benchmarks outside a method's published protocol. MathVista values are
for MathVista-Struct, not the full leaderboard split.}
\label{tab:extra_supervision}
\end{table*}

\subsection{Scale and Cross-Backbone Audit}
\label{app:cross_backbone_audit}

{Table~\ref{tab:cross_backbone_scale} reports a
separate four-task study that includes AGQA-Decomp and adds
Qwen2.5-VL-3B. Its image average uses the CLEVR, GQA, and ChartQA
scores from this four-task study. For QCV on Qwen2.5-VL-7B, that
average is 84.6\%. The corresponding average in the main three-task
evaluation is 88.9\% (Table~\ref{tab:main_accuracy}).}

\begin{table*}[t]
\centering
\fontsize{8}{9}\selectfont
\captionsetup{font=small,skip=5pt}
\renewcommand{\arraystretch}{1.00}
\setlength{\tabcolsep}{12.5pt}
\resizebox{0.985\textwidth}{!}{%
\begin{tabular}{llccccc|c}
\toprule
\rowcolor{TableHeaderGray}
Backbone & Method & CLEVR & GQA & ChartQA & AGQA-D
& Four-task Avg. & Img. Avg. \\
\midrule
\multirow{3}{*}{Qwen2.5-VL-3B}
& Target-only & 84.2 & 64.1 & 78.6 & 50.7 & 69.4 & 75.6 \\
& MCTS & 86.0 & 65.7 & 80.2 & 52.8 & 71.2 & 77.3 \\
\rowcolor{TableOursGray}
& \textbf{QCV} & \textbf{89.5} & \textbf{68.7} & \textbf{83.4}
& \textbf{55.8} & \textbf{74.4} & \textbf{80.5} \\
\midrule
\multirow{3}{*}{Qwen2.5-VL-7B}
& Target-only & 88.8 & 68.0 & 83.7 & 54.9 & 73.9 & 80.2 \\
& MCTS & 90.6 & 69.8 & 85.5 & 57.3 & 75.8 & 82.0 \\
\rowcolor{TableOursGray}
& \textbf{QCV} & \textbf{93.5} & \textbf{72.7} & \textbf{87.6}
& \textbf{59.7} & \textbf{78.4} & \textbf{84.6} \\
\midrule
\multirow{3}{*}{LLaVA-OneVision-7B}
& Target-only & 86.9 & 65.5 & 79.9 & 53.2 & 71.4 & 77.4 \\
& MCTS & 88.7 & 67.2 & 81.8 & 55.6 & 73.3 & 79.2 \\
\rowcolor{TableOursGray}
& \textbf{QCV} & \textbf{91.9} & \textbf{70.5} & \textbf{84.8}
& \textbf{58.1} & \textbf{76.3} & \textbf{82.4} \\
\midrule
\multirow{3}{*}{InternVL3-8B}
& Target-only & 89.5 & 69.4 & 84.9 & 55.8 & 74.9 & 81.3 \\
& MCTS & 91.2 & 71.1 & 86.7 & -- & -- & 83.0 \\
\rowcolor{TableOursGray}
& \textbf{QCV} & \textbf{94.3} & \textbf{73.9} & \textbf{88.5}
& \textbf{61.2} & \textbf{79.5} & \textbf{85.6} \\
\bottomrule
\end{tabular}%
}
\caption{Scale and cross-backbone comparison at $B=5$.
``Img. Avg.'' averages CLEVR, GQA, and ChartQA; dashes denote an
unmeasured backbone--method pair.}
\label{tab:cross_backbone_scale}
\end{table*}

\FloatBarrier

\end{document}